\documentclass[10pt,a4paper,logo]{paper}

\usepackage[all]{hypcap}
\usepackage[authoryear, round]{natbib}

\usepackage{nicefrac}
\usepackage{multirow}
\usepackage{dsfont}
\usepackage{makecell}
\usepackage{subcaption}
\usepackage{bbm}
\usepackage{wrapfig}
\usepackage{mathtools,xparse}
\usepackage{array}
\usepackage{scalerel}
\usepackage{adjustbox}
\usepackage{setspace}

\makeatletter
\@namedef{ver@everyshi.sty}{}
\makeatother

\definecolor{title_blue}{HTML}{204899}
\definecolor{cite_blue}{HTML}{044dc1}
\definecolor{cite_purple}{HTML}{7406a7}
\hypersetup{
    colorlinks = true,
    citecolor = {cite_blue},
    linkcolor = {cite_purple},
    urlcolor = {cite_purple},
}

\usepackage{xspace}
\usepackage{algorithm}
\usepackage{algpseudocode}
\usepackage{nicematrix}
\usepackage{pgfplots}
\usepackage{pgfplotstable}
\usepgfplotslibrary{groupplots}
\pgfplotsset{compat=1.18}

\usepackage[capitalize]{cleveref}
\crefname{section}{Section}{Sections}
\crefname{table}{Table}{Tables}
\crefname{figure}{Figure}{Figures}
\crefname{equation}{Equation}{Equations}
\crefname{appendix}{Appendix}{Appendices}

\makeatletter\def\input@path{{./}{../}}\makeatother
\graphicspath{{images/}{../}}

\makeatletter
\DeclareRobustCommand\onedot{\futurelet\@let@token\@onedot}
\def\@onedot{\ifx\@let@token.\else.\null\fi\xspace}
\def\eg{\emph{e.g}\onedot,~} 
\def\ie{\emph{i.e}\onedot,~}

\makeatother

\definecolor{refblue}{rgb}{0.21,0.49,0.74}
\newif\ifshowrevision\showrevisionfalse
\definecolor{revblue}{rgb}{0.0,0.25,0.85}
\newcommand{\rev}[1]{\ifshowrevision{\color{revblue}#1}\else#1\fi}
\newcommand{\revcolor}{\ifshowrevision\color{revblue}\fi}

\colorlet{bestcolor}{green!10}
\colorlet{secondcolor}{green!4}
\newcommand{\bestcell}[1]{\cellcolor{bestcolor}\textbf{#1}}
\newcommand{\secondcell}[1]{\cellcolor{secondcolor}#1}
\DeclareRobustCommand{\bestbox}[1]{{\setlength{\fboxsep}{1pt}\smash{\colorbox{bestcolor}{\vphantom{Ag}\textbf{#1}}}}}
\DeclareRobustCommand{\secondbox}[1]{{\setlength{\fboxsep}{1pt}\smash{\colorbox{secondcolor}{\vphantom{Ag}#1}}}}

\usepackage{xfp}
\ExplSyntaxOn
\NewExpandableDocumentCommand \fpfix { m }
  {
    \fp_eval:n { round(#1,1) }
    \fp_compare:nT { round(#1,1) = trunc(round(#1,1),0) } { .0 }
  }
\ExplSyntaxOff

\newcommand{\method}{ConAct\xspace}
\newcommand{\Method}{ConAct\xspace}

\newcommand{\tracker}{RLHND\xspace}   % 2026-09-26: no longer used in the paper text (the name is not mentioned anywhere)

\newcommand{\contactoffset}{\ensuremath{5\,\mathrm{cm}}}   % final value (2026-09-26); 1.5 cm before

\newcommand{\wujidof}{20}

\newcommand{\taskpnp}{Pick \& Place}   % unimanual
\newcommand{\taskbox}{Flip Plastic Bag} % bimanual: flip a plastic bag, push it away
\newcommand{\taskroll}{Replace Tissue Roll} % bimanual: pull the empty core off the holder, put a new roll on

\title{ConAct: Contact as Action for Multi-Fingered Robot Hand Policies from Human Videos}

\reportnumber{}

\author[1,\footnotesize{\textbf{*}}]{Beomjun Kim}
\author[1,\footnotesize{\textbf{*}}]{Seong Hyeon Park}
\author[1]{Seunghoon Sim}
\author[1]{Seungjun Moon}
\author[1,\footnotesize{$\dagger$}]{Jinwoo Shin}

\affil[1]{KAIST}

\correspondingauthor{Correspondence to: \email{jinwoos@kaist.ac.kr}.}


\begin{abstract}
Policies for multi-fingered robot hands are typically trained on teleoperated demonstrations, which are slow and costly to collect, especially for bimanual tasks.
Human videos offer a scalable alternative, yet they show where the hands move but not how firmly they press.
We argue that this missing contact is a key reason why policies pretrained on human videos still rely on many teleoperated demonstrations.
To address this limitation, we introduce \textbf{\method{}} (\underline{Con}tact as \underline{Act}ion), a bimanual policy for multi-fingered hands that learns from human videos with few teleoperated demonstrations.
Specifically, our key idea is to extend the point-based action representation shared by human and robot hands with contact, \ie a contact intensity at each 3D keypoint, which we label automatically on about 1M egocentric video episodes without any tactile sensor or manual annotation.
This design not only lets the policy learn from human videos how firmly to press, but also lets \rev{the predicted contact displace the keypoint targets of the robot hand at deployment}, without any force sensing.
On a real bimanual robot with two \wujidof{}-DoF hands, \method{} outperforms three Vision-Language-Action models pretrained on human videos on all three tasks at every amount of teleoperated demonstrations.
For example, with only 20 teleoperated demonstrations in total, it more than doubles the average success rate of the strongest baseline ($17.2\% \to 41.7\%$) and already matches a baseline trained with ten times more.
Our ablations further show that both the contact intensity and \rev{the displacement it drives} contribute substantially to this gain.
Moreover, on a bimanual task, \method{} more than quadruples the success rate of the best baseline with only five teleoperated demonstrations ($12.5\% \to 53.1\%$).
Videos are available at \url{https://beomjun02.github.io/conact}.

\end{abstract}

\begin{document}

\maketitle

% =====================================================================
% Introduction
% Flow (5 paragraphs + findings):
%   P1 — Data-scaling problem; teleoperation is the bottleneck, worst for
%        multi-fingered and bimanual hands
%   P2 — VLAs (robot-data and human-video) as the proposed fix; all still
%        adapt to a new platform with teleoperation -> the real question is
%        how much robot data human video saves
%   P3 — Point-based representations sidestep the embodiment gap + their
%        remaining limits (gripper-only, no contact, no internet-scale video)
%   P4 — Our approach: shared 21-keypoint + contact representation for both
%        hands, RLHND labels, pretraining with contact, DiT head.
%        Three advances.
%   P5 — Experiment teaser: two robots, three tasks, five baselines,
%        teleoperation share 0/50/100%
%   Findings — enumerated list (numbers are \tbd until results exist)
% =====================================================================

\section{Introduction}
\label{sec:intro}

% [ORIG 2026-09-24] Original wording kept for reference (replaced in the proofreading pass):
% Data scaling has been one of the most important drivers of recent progress in artificial intelligence, powering the rise of general-purpose systems in language, vision, and video. Robotics, by contrast, has yet to see its scaling moment. Robot trajectories cannot be scraped from the web, and every datapoint must be physically executed through teleoperation. Even the largest open robot datasets~\citep{o2023openx} remain orders of magnitude smaller than their counterparts in language and vision, and assembling them takes months or years of dedicated human effort.
% [ORIG 2026-09-26c] Before the abstract-aligned intro revision (name expansion, person-hours, positive tone, trimmed for p2):
% Unlike text and images, robot trajectories cannot be scraped from the web. Every demonstration must be physically executed, typically through teleoperation, and even the largest open robot datasets~\citep{o2023openx} remain orders of magnitude smaller than the corpora behind language and vision models. This scarcity is most acute for multi-fingered hands. Specifically, their action dimensionality far exceeds that of parallel-jaw grippers, so each demonstration is slower, costlier, and harder to collect cleanly, and bimanual tasks double the burden.
Unlike text and images, robot trajectories cannot be scraped from the web. Every demonstration must be physically executed, typically through teleoperation, and even the largest open robot datasets~\citep{o2023openx} remain orders of magnitude smaller than the corpora behind language and vision models. This scarcity is most acute for multi-fingered hands, whose action dimensionality far exceeds that of parallel-jaw grippers, so each demonstration is slower and costlier to collect, and bimanual tasks double the burden.

% [ORIG 2026-09-24] Original wording kept for reference (replaced in the proofreading pass):
% Robotic foundation models respond to this scarcity in two ways. First, Vision-Language-Action (VLA) models pool robot data across platforms~\citep{intelligence2025pi05}. Second, a growing line of work mines the vast pool of human videos available online~\citep{grauman2022ego4d} as a scalable substitute. For example, they learn ...
% ... Despite their success, however, both families are adapted to a new multi-fingered platform in the same way, \ie with hundreds of teleoperated demonstrations per task.
% [ORIG 2026-09-26c] Before the abstract-aligned intro revision (name expansion, person-hours, positive tone, trimmed for p2):
% To address this scarcity, a growing line of work mines the vast pool of human videos available online~\citep{grauman2022ego4d} as a scalable substitute. For example, prior works learn visual or reward representations from human videos~\citep{nair2023r3m}, extract coarse action priors from hand motion~\citep{bahl2023affordance}, or pretrain Vision-Language-Action (VLA) models on egocentric videos, \eg with hand pose as the action~\citep{vitra2025} or, most recently, with an end-effector action space shared between human and robot on 20K hours of video~\citep{nvidia2026gr00tn17}. However, these VLAs still adapt to a new multi-fingered platform with $100$ or more teleoperated demonstrations per task.
To address this scarcity, a growing line of work mines the vast pool of human videos available online~\citep{grauman2022ego4d} as a scalable substitute. For example, prior works learn visual or reward representations from human videos~\citep{nair2023r3m}, extract coarse action priors from hand motion~\citep{bahl2023affordance}, or pretrain Vision-Language-Action (VLA) models on egocentric videos, \eg with hand pose as the action~\citep{vitra2025} or with an action space shared between human and robot~\citep{nvidia2026gr00tn17}. However, these VLAs still adapt to a new multi-fingered platform with $100$ or more teleoperated demonstrations per task.

% [ORIG 2026-09-24] Original wording kept for reference (replaced in the proofreading pass):
% However, both families are adapted to a new multi-fingered platform in the same way, \ie with hundreds of teleoperated demonstrations per task. We argue that a key reason is what human videos leave out. Specifically, they reveal where the hands move but not how firmly they press, whereas a multi-fingered hand must apply the right contact to grasp, hold, and push objects, and teleoperated demonstrations supply this contact implicitly through the robot's own joint commands.
We argue that a key reason is what human videos leave out. Specifically, they show where the hands move but not how firmly they press. In teleoperated demonstrations, by contrast, the commanded finger joints close past the object surface, and the resulting tracking error produces the grip force. Hence, these demonstrations carry contact implicitly. For example, DexWild~\citep{tao2025dexwild} reports that policies trained on its human data alone reach only 3.6\% in-domain success, and notes that relying only on visual and kinematic data limits the performance in contact-rich tasks.

\begin{figure}[t]
\centering
% [FIG1 2026-09-25] The authors' Figure1.pdf; earlier images are kept below.
\includegraphics[width=\linewidth]{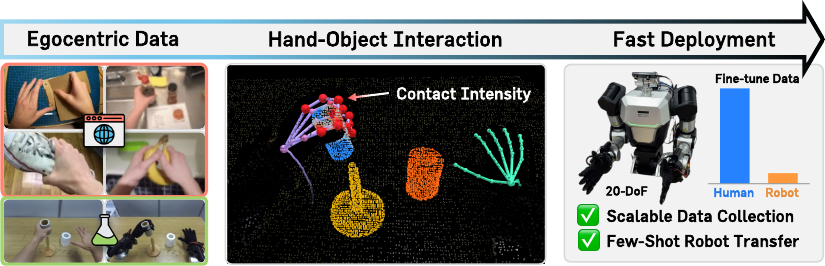}
% \includegraphics[width=0.74\linewidth]{fig1-draft-2026-09-24-trimmed.png}
% \includegraphics[width=\linewidth]{fig1-overview.pdf}
% TODO (figure, not rendered): the plot numbers are placeholders; they must match the teleoperation-scaling figure (fig:teleop-scaling).
\caption{\textbf{\Method.} (Left) We learn from egocentric human videos, \ie a large pretraining corpus and our own demonstrations. (Middle) From each video, we extract the 3D points of the hands and the objects together with a contact intensity at each hand keypoint, which is labeled automatically without any tactile sensor. The policy predicts these points and contact intensities as an action shared by human and robot hands. (Right) Human videos provide most of the fine-tuning data, and \method{} transfers to a bimanual robot with multi-fingered hands from few teleoperated demonstrations.}
% [ORIG 2026-09-26] Caption of the previous draft figure (left: model, right: success-rate plot):
% \caption{\textbf{\Method.} (Left) From the 3D points of both hands and the task-relevant objects and a language instruction, a diffusion transformer predicts the future hand keypoints and a contact intensity at each keypoint. The contact is labeled automatically from human videos and turned into force on the robot hand. (Right) Success rate versus the number of teleoperated robot demonstrations. \Method{} outperforms Vision-Language-Action models pretrained on human videos when robot demonstrations are scarce.}
% [ORIG 2026-09-24] Previous caption:
% \caption{\textbf{\Method.} Human videos show where the hands move but not how firmly they press. \Method{} treats contact as an action shared by human and robot hands. Specifically, it estimates a contact intensity at each hand keypoint from ordinary videos without tactile sensors, learns to predict it from pretraining onward, and turns it into force on robot hands whose kinematics differ from the human hand. As a result, bimanual policies for multi-fingered hands are learned from human videos with few teleoperated demonstrations.}
\label{fig:teaser}
\end{figure}

Meanwhile, point-based representations make the kinematic part of this transfer cheap. They describe the scene and the hand by 3D points, \eg on the object surfaces and at the fingertips, rather than by images or robot-specific joint angles~\citep{pointpolicy}. Since these points live in the same metric space for human and robot hands, a human trajectory directly serves as a target for the robot, and recent works extend this idea to multi-fingered hands~\citep{guzey2026aina,wu2026hug}. However, the points describe only where the hand goes, so these works close the fingers by fixed rules and name the missing force as a limitation. Other works obtain contact from physics simulation~\citep{mu2026deximit} or from tactile gloves and robot tactile sensors~\citep{zhang2026ttp}. Hence, learning from ordinary human videos how firmly the hand presses remains open.

In this paper, we introduce \textbf{\method{}} (\underline{Con}tact as \underline{Act}ion), a bimanual policy for multi-fingered hands that learns from human videos with few teleoperated demonstrations. Our key idea is to treat contact as an action shared by human and robot hands, and our contributions are threefold. First, we extend point-based representations with a contact intensity at each of the 21 MANO keypoints~\citep{romero2022embodied} of each hand, so that they specify how firmly each keypoint presses in addition to where it goes (\cref{fig:teaser}). Second, we supervise this contact at scale without any tactile sensor or manual annotation. Specifically, we label about 1M egocentric episodes and our human demonstrations automatically with the video-based hand tracker \tracker{}~\citep{rlhnd2026}, so that the policy learns contact from pretraining onward. Third, we \rev{apply the predicted contact to the robot hand by displacing its keypoint targets,} without hand-specific grip heuristics, and deploy the policy on a real bimanual robot~\citep{rainbow2024rby1} with two \wujidof{}-DoF hands~\citep{wuji2025hand}.

We evaluate \method{} on this robot across one unimanual and two bimanual tasks, and compare it against three VLAs pretrained on human videos, \ie VITRA~\citep{vitra2025}, EgoVLA~\citep{yang2025egovla}, and GR00T~N1.7~\citep{nvidia2026gr00tn17}. Every method is fine-tuned on the same human demonstrations plus $10$\%, $50$\%, or $100$\% of the teleoperated ones. Notably, the $200$ teleoperated demonstrations took expert operators $3$ person-hours, whereas as many human demonstrations took only $0.5$, \ie about one sixth. \Method{} outperforms every baseline on all three tasks at every amount of teleoperation data. For example, with only $20$ teleoperated demonstrations in total, it more than doubles the average success rate of the strongest baseline ($17.2\% \to 41.7\%$) and already matches a baseline trained with ten times more. On a bimanual task, it more than quadruples the success rate of the best baseline with only five teleoperated demonstrations ($12.5\% \to 53.1\%$). Our ablations show that both the contact intensity and \rev{the displacement it drives} contribute substantially.
Overall, our work highlights that human videos can teach robot hands not only where to move but also how firmly to press, and we believe it could inspire further research on human-to-robot transfer.

% =====================================================================
% Related Work (restructured 2026-09-24)
%   (1) Robot Policy Learning from Human Videos: one plain survey paragraph
%       (incl. point-based policies), then one paragraph per compared baseline
%   (2) Contact and Force from Human Videos: the key idea, plain paragraphs
% =====================================================================
\section{Related Work}
\label{sec:related}

\subsection{Robot Policy Learning from Human Videos}

Learning robot policies from human videos has been actively studied to reduce the need for robot data. For example, prior works learn visual representations from egocentric videos~\citep{nair2023r3m,ma2023vip,karamcheti2023language,majumdar2023vc1}, or extract affordances, point trajectories, and hand motions from human videos to guide imitation learning~\citep{bahl2023affordance,bharadhwaj2024track2act,bharadhwaj2024gen2act,wen2023motiontracks,mandikal2022dexvip,shaw2023videodex}. Building on a long line of keypoint representations for manipulation~\citep{manuelli2019kpam,simeonov2022ndf,huang2024rekep,liu2024moka,yuan2024robopoint,levy2024p3po}, point-based policies~\citep{pointpolicy,pointbridge} express both the observation and the action as 3D points shared by the human hand and the robot gripper, and recent works extend them to multi-fingered hands by predicting fingertip trajectories~\citep{guzey2026aina} or static grasps~\citep{wu2026hug}. Other works close the gap by inpainting the robot into human videos~\citep{lepert2025phantom} or by converting human demonstrations into robot data in simulation~\citep{mu2026deximit,yang2026contactanchored,chen2026v2pmanip,ren2026c2dex,zhu2026contactwrench}. We treat point representations, including trajectory sketches~\citep{gu2024rttrajectory} and 3D flow~\citep{yuan2024generalflow}, as prior work rather than as our contribution, and \method{} extends the point-based formulation to both hands with the full MANO layout and a contact intensity per keypoint. Most relevant to our setting are VLAs pretrained on large corpora of egocentric videos, which we compare against, rather than VLAs pretrained on robot data alone, \eg $\pi_{0.5}$~\citep{intelligence2025pi05}, since \method{} likewise learns from human videos with few teleoperated demonstrations.

Among the former, \textbf{VITRA}~\citep{vitra2025} pretrains a VLA on a large corpus of egocentric human hand videos, treating the robot hand action space as a subspace of the human one, but adapts to a robot with many teleoperated demonstrations, \eg $2610$ in their setting. We pretrain on the same corpus, but condition a diffusion transformer on point tokens instead of a vision-language backbone. \textbf{EgoVLA}~\citep{yang2025egovla} and Being-H0~\citep{luo2025beingh0} likewise pretrain VLAs on egocentric human videos with hand pose as an intermediate action, and adapt to a robot with teleoperated demonstrations. \textbf{GR00T~N1.7}~\citep{nvidia2026gr00tn17} pretrains on robot data together with the 20K hours of egocentric human videos of EgoScale~\citep{zheng2026egoscale}, using a relative end-effector action space shared between human and robot, and is the closest large-scale counterpart to our setting. We compare against the three models in bold, fine-tuned on the same human and teleoperated demonstrations (\cref{subsec:exp_setup}).

\subsection{Contact and Force from Human Videos}

In computer vision, prior works detect whether a hand is in contact in internet images~\citep{shan2020understanding,narasimhaswamy2020contact}, recover grasp contact on object surfaces~\citep{brahmbhatt2020contactpose,grady2021contactopt}, estimate hand pressure from RGB images~\citep{grady2022pressurevision,grady2024pressurevisionpp,zhao2024egopressure}, and infer the forces of human--object interactions from monocular videos~\citep{li2019estimating,ehsani2020force}. Most recently, tactile signals over the whole hand are predicted from egocentric videos with models trained on tactile-glove recordings~\citep{zhang2026egotac,zhou2026touchsight}. However, these works treat contact as a perception output rather than as something a robot executes. We build on this line of work through the \tracker{} hand tracker~\citep{rlhnd2026}, which performs hand-mesh recovery~\citep{pavlakos2024reconstructing,hawor2024} with a video foundation model and also estimates contact over the hand surface, and use it to label contact in every human video we train on (\cref{subsec:data}).

In robot learning, force from humans is instead recorded with tactile gloves or exoskeletons for robots equipped with tactile sensors~\citep{adeniji2025feeltheforce,zhang2026ttp,xu2025dexumi}, which limits the data to what such devices collect. Other policies use contact in different forms, \eg as the point a gripper should touch~\citep{cui2026cap}, as a target for pretraining visual features~\citep{gavryushin2025maple}, or as a force goal predicted from images~\citep{collins2024forcesight}. Meanwhile, point-based hand policies without robot data close the fingers by fixed rules~\citep{guzey2026aina,wu2026hug}, and simulation-based methods obtain contact from grasp optimization or physics~\citep{mu2026deximit,yang2026contactanchored}. In contrast, \method{} learns from ordinary videos how firmly each keypoint presses and \rev{applies the predicted contact to robot hands} without tactile sensing.

% =====================================================================
% Method — \method{}
% Structure (revised):
%   3.1 Overview
%   3.2 Data            (Human Video Collection -> Object-point extraction
%                        -> Hand-point extraction -> Contact-point annotation)
%   3.3 Policy Training (Pretraining -> Fine-tuning)
%   3.4 Policy Inference
% Robot hardware now lives in §4.1 Experimental Setup.
% =====================================================================
\section{\Method{}: Contact as Action}
\label{sec:method}

\begin{figure}[t]
    \centering
    \includegraphics[width=\linewidth]{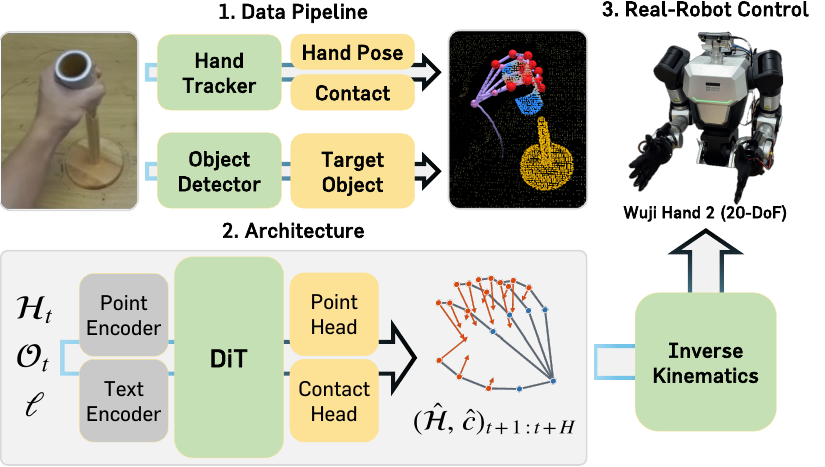}
    % TODO (figure, not rendered): redraw the image: it shows six keypoints, manual binary contact annotation, contact only at fine-tuning, an autoregressive head, joint-offset force injection, one hand, and ``Hand (6-DoF)''; panel (1) should read ``Point and contact extraction''; the encoders feed the DiT directly, without a transformer encoder, and contact is an output only
    \caption{\textbf{Overview.} (1) Point and contact extraction: from an egocentric frame and a task description, we extract \textit{object points} with text-prompted segmentation and depth. Then, a hand tracker reconstructs the mesh of each hand, from which we take the \textit{21 MANO keypoints} and a \textit{contact intensity} per keypoint, without any tactile sensor. (2) Architecture and training: a Sentence Transformer encodes the language instruction and the object names, PointNet the object points, and an MLP the keypoints of both hands into tokens. Then, a diffusion transformer attends to them together with $H$ action tokens and generates the next $H$ keypoint positions $\hat{\mathcal{H}}_{t+1:t+H}$ and contact intensities $\hat{c}_{t+1:t+H}$ of both hands, which a keypoint head and a contact head produce from the same tokens, in pretraining and fine-tuning alike. (3) Deployment: the predicted contact displaces each keypoint target along the direction in which the finger closes, and inverse kinematics maps the displaced targets to the joint targets of the arm and the hand\rev{, so the hand presses where contact is predicted}.}
\label{fig:point_extraction}
\end{figure}

\Method{} is a bimanual policy for multi-fingered hands that treats contact as an action shared by human and robot hands. Specifically, the policy observes the 3D points of the task-relevant objects and the 21 MANO keypoints of each hand, and predicts the future keypoints together with a contact intensity at each of them (\cref{fig:point_extraction}). In this section, we first describe how we extract the keypoints and their contact from videos without any tactile sensor (\cref{subsec:data}). Then, we describe how we train a diffusion transformer to predict them (\cref{subsec:policy_learning}) and how we \rev{apply the predicted contact to a robot hand} (\cref{subsec:inference}).

\subsection{Data}
\label{subsec:data}

\paragraph{Human videos.}
We pretrain on the {VITRA} corpus~\citep{vitra2025}, which provides about $1$M egocentric episodes with language captions and hand tracks. For fine-tuning, we record task-specific demonstrations with an ego-view ZED~Mini stereo camera and the operator's bare hands, which is substantially faster than teleoperation, \ie $0.5$ person-hours for our $200$ demonstrations versus $3$ person-hours of expert teleoperation for the same number (\cref{app:data-details}).

\paragraph{Object points.}
We segment each task-relevant object by its name with a text-prompted video segmenter and lift $512$ points of its mask to 3D with stereo depth (monocular depth for the pretraining corpus), which gives the object points at every frame (\cref{app:data-details}).

\begin{figure}[t]
\centering
\includegraphics[width=\linewidth]{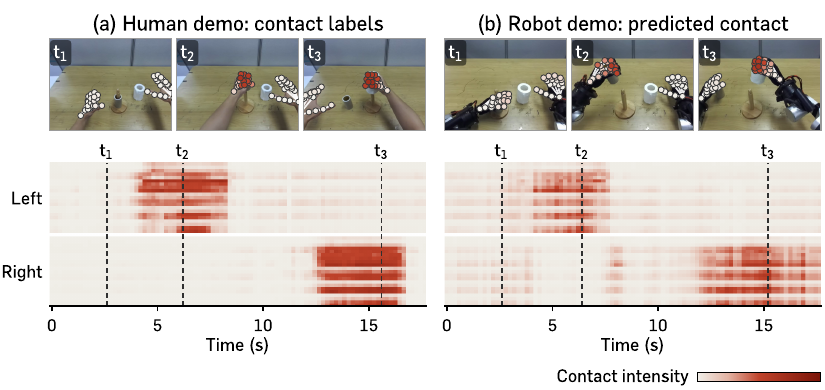}
\caption{\textbf{Contact from human videos to robot hands.}
    (a) Contact intensities labeled by the hand tracker on one of our human demonstrations of \taskroll{}, aggregated to the 21 keypoints of each hand. (b) Contact intensities predicted by \method{} on the robot hands for the same task, which drive the \rev{contact-driven displacement} (\cref{subsec:inference}).}
\label{fig:contact-vis}
\end{figure}

\paragraph{Hand keypoints and contact.}
We represent each hand, human or robot, by the 21 MANO keypoints~\citep{romero2022embodied}, each with a 3D position and a contact intensity. We need contact because a point-only policy predicts where the hand goes but not how firmly it presses. Specifically, once contact is established, hand and object points stop moving even as the hand continues to apply force, so point trajectories alone cannot distinguish a light touch from a firm grasp. We obtain both from video with the \tracker{} hand tracker~\citep{rlhnd2026}, which jointly predicts the hand mesh and a contact probability at each of its vertices. We take the keypoints from the mesh and aggregate the vertex probabilities around each keypoint. The aggregate grows with the contact area around the keypoint, so we interpret it as how firmly the keypoint presses, \ie its contact intensity, which gives a contact vector $c_t \in [0,1]^{21}$ per hand (\cref{fig:contact-vis}a and \cref{app:hand-tracker}). For our demonstrations, we also align the scale of the hands to the stereo depth of the wrist at every frame (\cref{app:data-details}). For the pretraining corpus, we keep the keypoints of VITRA's hand tracks and add the contact of the tracker. On the robot, the keypoints are sites on the hand model, computed by forward kinematics.
% We report the agreement of the contact labels with reference contact in \cref{app:auto-contact} and show examples in \cref{fig:contact-vis}.

\subsection{Policy Training}
\label{subsec:policy_learning}

\paragraph{Architecture.}
We instantiate the policy as a diffusion transformer (DiT)~\citep{peebles2023dit}. It observes the language instruction that specifies the task, the names of up to four task-relevant objects, and, from the current frame, the points of these objects and the keypoints of both hands, each encoded into tokens by a lightweight encoder (\cref{app:arch-details}). We note that contact is not part of the observation, so the robot needs no contact sensing. The DiT takes these observation tokens followed by $H=16$ action tokens, one per future step, and from each action token, a keypoint head and a contact head predict the keypoints of both hands and their contact intensities,
\begin{equation}
a_{t+h} \;=\; \big[\hat{\mathcal{H}}_{t+h},\; \hat{c}_{t+h}\big], \qquad \hat{\mathcal{H}}_{t+h} \in \mathbb{R}^{42 \times 3},\;\; \hat{c}_{t+h} \in [0,1]^{42}.
\label{eq:action}
\end{equation}

\paragraph{Objective.}
The keypoint head is trained with rectified flow~\citep{liu2023rectifiedflow,lipman2023flowmatching}, \ie it predicts the velocity $\hat{v}$ that transports Gaussian noise $\epsilon$ toward the target chunk $d$ along $d_\tau = (1-\tau)\,\epsilon + \tau\,d$, where $d$ holds the displacements of the keypoints from their current positions, and the generated displacements are added to the current keypoints to give $\hat{\mathcal{H}}_{t+1:t+H}$. The contact head is trained with a binary cross-entropy against the continuous intensity labels, without a positive-class weight, so that it regresses the intensity:
\begin{equation}
\begin{gathered}
\mathcal{L} \;=\; \mathcal{L}_{\mathrm{act}} + \lambda\,\mathcal{L}_{\mathrm{ct}},
\qquad
\mathcal{L}_{\mathrm{act}} \;=\; \mathbb{E}_{\tau,\epsilon}\big\lVert \hat{v}(d_\tau, \tau) - (d - \epsilon) \big\rVert_2^2, \\
\mathcal{L}_{\mathrm{ct}} \;=\; \frac{1}{H\,K}\sum_{h=1}^{H}\sum_{k=1}^{K} \mathrm{BCE}\big(\hat{c}_{t+h,k},\, c_{t+h,k}\big),
\end{gathered}
\label{eq:loss_ft}
\end{equation}
with $K=42$ and $\lambda = 1$. We detach the input of the contact head, so that the contact loss does not change the predicted keypoints and contact affects the robot only at deployment (\cref{subsec:inference}).

\paragraph{Pretraining and fine-tuning.}
We pretrain the policy from random initialization on the VITRA corpus with the contact labels of the hand tracker, and fine-tune it with the same objective as a single policy for all three tasks, on the human demonstrations of all tasks and $10$\%, $50$\%, or $100$\% of the teleoperated demonstrations of each task. The teleoperated demonstrations are converted to the same representation, \ie their keypoints come from forward kinematics of the measured joint states and their object points from the same pipeline. They carry no contact labels, so the contact loss is masked on them. Hands absent from a clip, including the unused hand of our unimanual task, are masked out of both losses (\cref{app:arch-details}). Training details are in \cref{app:training}.

\subsection{Policy Inference}
\label{subsec:inference}

\paragraph{Perception.}
At deployment, we segment the task-relevant objects by their names and lift their points to 3D with stereo depth, as for our demonstrations, and compute the robot's hand keypoints by forward kinematics at the 21 mapped sites of each hand. All points are expressed in the camera frame, as in training (\cref{app:arch-details}).

\paragraph{\rev{Contact-driven displacement.}}
Point targets cannot express how firmly to press. Therefore, we realize contact by displacing the targets of inverse kinematics (IK). Specifically, for each robot hand, we map the 21 keypoints to sites on its kinematic model and estimate a unit normal $\mathbf{n}_k$ at each site from the flexion direction of the motor that drives it, \ie the direction in which the site moves as the finger closes toward an object (\cref{app:wuji}). Then, we displace each predicted keypoint $\hat{\mathbf{x}}_k$ along its normal in proportion to its predicted contact intensity $\hat{c}_k$ (\cref{fig:contact-vis}b),
\begin{equation}
\tilde{\mathbf{x}}_k \;=\; \hat{\mathbf{x}}_k + \delta\,\hat{c}_k\,\mathbf{n}_k,
\label{eq:contact-displacement}
\end{equation}
with a single scalar $\delta = \contactoffset$ shared by all keypoints, tasks, and objects\rev{, chosen by a coarse sweep}. In practice, the predicted intensities rarely exceed $0.5$, so the displacement stays below $2.5$\,cm. Intuitively, a keypoint predicted to be in contact is commanded slightly beyond the object surface, and the position-controlled joints that track it press the hand into the object \rev{harder at a higher predicted intensity}. Keypoints with no predicted contact keep their predicted positions. We note that the rule involves only the mapped sites and their normals, so it requires no hand-specific grip heuristics.

\paragraph{Execution.}
The policy generates a chunk of $H = 16$ steps, which the robot executes in full at $20$\,Hz before the policy re-plans from a new observation. At each step, IK converts the displaced targets $\tilde{\mathbf{x}}_{1:21}$ of each hand into joint targets for the arm and the hand, which we linearly interpolate to $100$\,Hz for the arms and $500$\,Hz for the hands. The IK weights the error of each keypoint more heavily as its predicted contact grows, so that the keypoints in contact are tracked most closely (\emph{contact-weighted IK}, \cref{app:wuji}).
% [INSPIRE-OFF 2026-09-24] OpenArm + Inspire content, off until those experiments exist; search INSPIRE-OFF to restore.
% (was) ... \todo{controller and rate on the OpenArm}. Since the policy never refers to robot joints, we deploy the checkpoint trained on human data alone on both robots with only the robot model, the mapped sites, and their surface normals changed. Teleoperated demonstrations, when used, are specific to each robot (\cref{subsec:exp_setup}).

% =====================================================================
% Experiments
% Structure:
%   4.1 Experimental Setup (hardware, tasks, data regimes, baselines, protocol)
%   4.2 Main Results (main figure, 10/50/100% -- Q1, Q2; generalization -- Q3; 4.2 and 4.3 merged on 2026-09-24 to save space)
%   [INSPIRE-OFF] Transfer Across Hands (OpenArm + Inspire vs RB-Y1 + Wuji) -- commented out below
%   4.3 Ablation Study (contact labels in pretraining, binary labels, force injection; AR and w/o pretraining removed 2026-09-24)
%   Lowest teleoperation regime is 10% (the 0% setting was removed on 2026-09-24).
%   Analyses inherited from the six-keypoint variant live in the appendix.
% =====================================================================
\section{Experiments}
\label{sec:exp}

% [FIG3-OFF 2026-09-24] Real-world rollout figure (fig:rollout) commented out until new rollouts exist; search FIG3-OFF to restore.
% (2026-09-25) Replaced by figures/rollouts.tex (the authors' Figure4.pdf), input before figures/teleop_scaling.
% \begin{figure}[t]
%     \centering
%     \includegraphics[width=\linewidth]{fig3-real-rollouts.pdf}
%     % TODO (figure, not rendered): replace the image: it shows the previous task set on the Inspire hand
%     \caption{\textbf{Real-world rollouts.} Successful executions of \method{} on the three tasks, unimanual pick-and-place and the two bimanual tasks, on the RB-Y1 with Wuji hands.}
%     \label{fig:rollout}
% \end{figure}

In this section, we demonstrate the effectiveness of \method{} on real-robot manipulation tasks. Specifically, we describe the experimental setup in \cref{subsec:exp_setup}, present the main results in \cref{subsec:exp_main}, and ablate the contact design in \cref{subsec:exp_ablation}. We aim to answer the following questions:
\begin{itemize}[leftmargin=1.5em,itemsep=2pt]
  \item \textbf{Q1.} How efficiently does \method{} use teleoperation data compared with VLA baselines?
  \item \textbf{Q2.} How much does contact as action contribute to this efficiency?
% [INSPIRE-OFF 2026-09-24] OpenArm + Inspire content, off until those experiments exist; search INSPIRE-OFF to restore.
%   \item \textbf{Q3.} Does the same recipe serve hands with different kinematics?
  \item \textbf{Q3.} Can \method{} generalize to scenes with a distractor?
\end{itemize}

\subsection{Experimental Setup}
\label{subsec:exp_setup}

% =====================================================================
% [ICLR 2027] Real-world rollouts per task (2026-09-25): the authors'
% Figure4.pdf (cropped export of Figure4.pptx). Placed directly above the
% teleoperation-scaling figure (fig:teleop-scaling).
% =====================================================================
\begin{figure}[t]
\centering
\includegraphics[width=\linewidth]{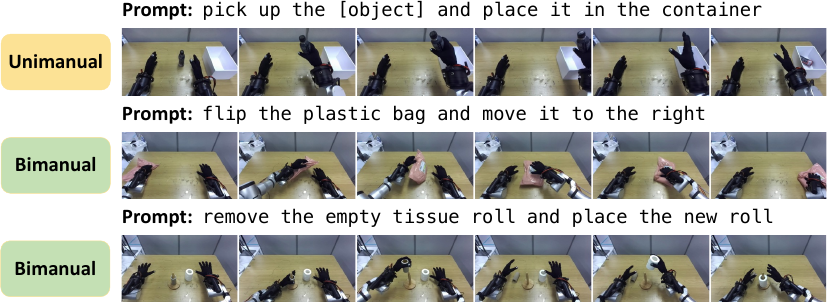}
\caption{\textbf{Real-world rollouts.} Rollouts of a single \method{} policy on the three tasks with the RB-Y1 and two Wuji hands, each shown with the language prompt that specifies the task.}
\label{fig:rollout}
\end{figure}

% [2026-09-26] The Figure 5 plot (figures/teleop_scaling.tex) is replaced by a table with the measured values.
% \input{figures/teleop_scaling_prev}

\paragraph{Hardware.}
% [INSPIRE-OFF 2026-09-24] OpenArm + Inspire content, off until those experiments exist; search INSPIRE-OFF to restore.
% (was) We deploy \method{} on two robots. The first is an {OpenArm} bimanual arm equipped with two Inspire {RH56F1} hands, each with six actuated DoF. The second is an {RB-Y1} equipped with two Wuji Hand~2 hands, each with \wujidof{} actuated DoF (\cref{app:wuji}).
We deploy \method{} on an {RB-Y1} with two Wuji hands (Wuji Hand~2), each with \wujidof{} actuated DoF (\cref{app:wuji}). A {ZED~Mini} stereo camera on the robot's head, the same model as for the human demonstrations, is mounted to approximate their egocentric viewpoint and provides rectified $1280\times720$ frames. Fast-FoundationStereo~\citep{wen2026fastfoundationstereo} computes depth from the stereo pair for the fine-tuning data and at deployment (\cref{app:data-details}).

\paragraph{Tasks.}
We evaluate on three real-world tasks, one unimanual and two bimanual (\cref{fig:rollout}):
\begin{itemize}[leftmargin=1.5em,itemsep=2pt]
  \item \textbf{\taskpnp{}} (unimanual). The right hand picks up one of four objects, \ie a bottle, a box, a doll, and a ball, at one of $16$ positions on a $4 \times 4$ grid and places it into a container.
  \item \textbf{\taskbox{}} (bimanual). The left hand flips a plastic bag over, and then the right hand pushes it to a target region.
  \item \textbf{\taskroll{}} (bimanual). The left hand pulls the empty core of a used-up tissue roll off a vertical holder, and then the right hand puts a new tissue roll on.
\end{itemize}
We collect $200$ human demonstrations and $200$ teleoperated demonstrations, split across tasks, \ie $100$ for \taskpnp{} ($25$ per object) and $50$ for each bimanual task. We train a single policy for all three tasks, which identifies the task from its language instruction (\cref{fig:rollout}). The bimanual tasks differ in coordination, \ie both hands act on the same object in turn in \taskbox{}, whereas each hand handles a different object in \taskroll{}. We provide the task setup and success criteria in \cref{app:setup,app:success}.

\paragraph{Data regimes and evaluation.}
We fix the human fine-tuning data, \ie every method is fine-tuned on the same in-house human demonstrations after its own pretraining, and vary only the amount of teleoperation data. Specifically, we fine-tune every method with $10$\%, $50$\%, or $100$\% of the teleoperated demonstrations of each task, with the same subsets for every method. For example, $10$\% amounts to $20$ demonstrations in total, \ie $10$ for \taskpnp{} and $5$ for each bimanual task. We report the single-attempt success rate (\%) over $16$ trials per task and object, \ie $64$ for \taskpnp{} with its four objects and $16$ for each bimanual task, with the same initial configurations for every method. In bimanual tasks, partial success counts as $0.5$ (\cref{app:success}).

\paragraph{Baselines.}
We compare \method{} against three Vision-Language-Action (VLA) models that are likewise pretrained on human videos. Specifically, \textbf{VITRA}~\citep{vitra2025} and \textbf{EgoVLA}~\citep{yang2025egovla} are pretrained on egocentric human videos with hand pose as an intermediate action. \textbf{GR00T~N1.7}~\citep{nvidia2026gr00tn17} is pretrained on large robot datasets and the 20K hours of egocentric human videos of EgoScale~\citep{zheng2026egoscale} with a relative end-effector action space shared between human and robot. Like \method{}, we fine-tune every baseline from its public checkpoint as a single model for all three tasks, on the same human demonstrations converted to its action space, \ie with our IK solver or as MANO parameters, and on the same teleoperated demonstrations (\cref{app:baselines}).

% =====================================================================

% =====================================================================
% [2026-09-26] Main results as a table (replaces the Figure 5 plot, figures/teleop_scaling.tex).
% Measured success rates from the authors: Pick & Place over 64 trials (k/64), the two bimanual
% tasks over 32 trials (k/32). Average = mean of the three tasks, from the unrounded values.
% =====================================================================
\begin{table}[t]
\centering
% \small
\caption{\textbf{Success rate versus teleoperation data.}
    Success rate (\%) of each method fine-tuned on the same human demonstrations plus 10\%, 50\%, or 100\% of the teleoperated demonstrations of each task, \ie up to $100$ for \taskpnp{} and $50$ for each bimanual task, on the RB-Y1 with two Wuji hands (\cref{app:teleop}). We denote \bestbox{best} and \secondbox{second best} values.
}\label{tab:main-results}
\setlength{\tabcolsep}{3.6pt}
\begin{NiceTabular}{l ccc ccc ccc ccc}
    \toprule
    & \multicolumn{3}{c}{Unimanual} & \multicolumn{6}{c}{Bimanual} & & & \\
    \cmidrule(lr){2-4} \cmidrule(lr){5-10}
    & \multicolumn{3}{c}{\taskpnp} & \multicolumn{3}{c}{\taskroll} & \multicolumn{3}{c}{\taskbox} & \multicolumn{3}{c}{Average} \\
    \cmidrule(lr){2-4} \cmidrule(lr){5-7} \cmidrule(lr){8-10} \cmidrule(lr){11-13}
    Method & 10\% & 50\% & 100\% & 10\% & 50\% & 100\% & 10\% & 50\% & 100\% & 10\% & 50\% & 100\% \\
    \midrule
    VITRA      & \secondcell{39.1} & \secondcell{68.8} & \secondcell{82.8} & 6.3  & \secondcell{56.3} & \secondcell{59.4} & 6.3  & \secondcell{21.9} & \secondcell{50.0} & \secondcell{17.2} & \secondcell{49.0} & \secondcell{64.1} \\
    EgoVLA     & 14.1 & 42.2 & 64.1 & \secondcell{12.5} & 15.6 & 50.0 & \secondcell{12.5} & 15.6 & 43.8 & 13.0 & 24.5 & 52.6 \\
    GR00T~N1.7 & 15.6 & 39.1 & 56.3 & \secondcell{12.5} & 25.0 & 34.4 & 9.4  & 15.6 & 31.3 & 12.5 & 26.6 & 40.6 \\
    \midrule
    \textbf{Ours} & \bestcell{56.3} & \bestcell{87.5} & \bestcell{89.1} & \bestcell{53.1} & \bestcell{62.5} & \bestcell{75.0} & \bestcell{15.6} & \bestcell{28.1} & \bestcell{53.1} & \bestcell{41.7} & \bestcell{59.4} & \bestcell{72.4} \\
    \bottomrule
\end{NiceTabular}
\end{table}

\subsection{Main Results}
\label{subsec:exp_main}

\paragraph{Efficiency (Q1).}
As shown in \cref{tab:main-results}, \method{} outperforms every baseline on all three tasks at every amount of teleoperation data, and its margin grows as the teleoperation data shrinks. Averaged over the tasks, it improves over VITRA, the strongest baseline, by a relative $13$\% with $100$\% ($64.1\% \to 72.4\%$), $21$\% with $50$\% ($49.0\% \to 59.4\%$), and $142$\% with $10$\% ($17.2\% \to 41.7\%$). In other words, \method{} matches the baselines with far fewer teleoperated demonstrations. For example, with $10$\%, it already exceeds GR00T~N1.7 trained with all of them on average ($41.7$\% vs.\ $40.6$\%), and with $50$\%, it exceeds every baseline trained with all of them on \taskpnp{} ($87.5$\% vs.\ at most $82.8$\%) and on \taskroll{} ($62.5$\% vs.\ at most $59.4$\%). On \taskpnp{}, \method{} nearly saturates with $50$\% ($87.5$\% vs.\ $89.1$\% with $100$\%), whereas VITRA still gains $14.0$ points from the other half. Moreover, when the teleoperation data shrinks from $100$\% to $10$\%, \method{} retains $58$\% of its average success, whereas every baseline retains at most $31$\%.

\paragraph{Scarce teleoperation data (Q1).}
With $10$\% of the teleoperation data, \method{} attains $56.3$\% on \taskpnp{}, compared with $39.1$\% for VITRA, and matches GR00T~N1.7 trained with all of the teleoperated demonstrations. The gap is even larger on \taskroll{}, where \method{} attains $53.1$\%, whereas every baseline stays at or below $12.5$\%. On \taskbox{}, the most challenging task, \method{} still leads with little data ($15.6$\% vs.\ at most $12.5$\%). The baselines learn less efficiently from the human demonstrations, since none of them represents the hand by points that human and robot hands share. Instead, they predict joint angles or MANO parameters, which must be mapped from one hand to the other. EgoVLA suffers the most from this mapping, \ie its predicted MANO hands often retarget to implausible robot hand poses, so many of its failures come from the retargeting itself rather than from the predicted hand motion. \method{} shows no distinctive failure mode, and its failures concentrate on the tasks that are also hard for the baselines. For example, the plastic bag of \taskbox{} is deformable, which makes its points harder to estimate, and its soft surface pushes back little, so the contact intensity on it is less well defined.
% [FIG3-OFF 2026-09-24] Real-world rollout figure (fig:rollout) commented out until new rollouts exist; search FIG3-OFF to restore.
% We provide representative successful rollouts in \cref{fig:rollout}.

\paragraph{Contact versus teleoperation data (Q2).}
We argued that the missing contact is a key reason why policies pretrained on human videos still rely on many teleoperated demonstrations (\cref{sec:intro}). To test this, we deploy \method{} with $\delta = 0$ in \cref{eq:contact-displacement} (\emph{\rev{w/o displacement}}), \ie without the contact-driven displacement but with the contact-weighted IK. Since the contact head is detached, the contact loss does not change the predicted keypoints, so this isolates the contribution of the \rev{displacement} in \cref{eq:contact-displacement}. With $10$\% of the teleoperation data, the \rev{displacement} raises the success rate on \taskpnp{} from $25.0$\% ($\delta = 0$) to $56.3$\% (\cref{tab:ablation}), well above the $39.1$\% of VITRA, the strongest baseline.

% [INSPIRE-OFF 2026-09-24] OpenArm + Inspire content, off until those experiments exist; search INSPIRE-OFF to restore.
% % =====================================================================
% \subsection{Transfer Across Hands}
% \label{subsec:exp_wuji}
%
% The two rows of \cref{fig:teleop-scaling} apply the same recipe to hands with very different kinematics (Q3), \ie the \wujidof{}-DoF Wuji hand and the six-DoF Inspire hand. At $0$\%, both robots run the same checkpoint trained on human data alone, where only the robot model, the mapped sites, and their surface normals differ (\cref{subsec:inference}). At $50$\% and $100$\%, we fine-tune each robot on its own teleoperated demonstrations. Without robot data, \method{} reaches \tbd\% average success on the RB-Y1 with Wuji hands and \tbd\% on the OpenArm with Inspire hands, \ie a gap of \tbd{} points, and the gap \todo{narrows / persists} with teleoperation data.
%
% Two design choices allow the same checkpoint to run on both hands. First, contact is defined on the keypoints rather than on the joints, so the same predicted intensity becomes force on each hand through that hand's own surface normals. Second, with 21 position targets per hand, inverse kinematics is over-determined on both hands, so the free DoF that six keypoints left on hands with many joints do not arise (\cref{app:retargeting}). \todo{results: retargeting residual on each hand; per-hand failure modes; Wuji rollouts in \cref{fig:rollout}}

% =====================================================================

\paragraph{Generalization (Q3).}
We evaluate \method{} and the baselines on \taskpnp{} with $10$\% of the teleoperation data in scenes \emph{with a distractor}, which the demonstrations never show. Specifically, in each of $16$ trials, we place the target object and a distractor object at random positions on the table, whereas the table holds only the target in training. As shown in \cref{tab:generalization}, \method{} keeps its success rate of $56.3$\% from the training scene, whereas every baseline collapses. For example, VITRA drops from $39.1$\% to $6.3$\%, losing $84$\% of its success, and EgoVLA and GR00T~N1.7 fail in every trial. We attribute this robustness to what \method{} observes. The baselines encode the raw image, so the distractor shifts their visual features away from those seen in training and can draw the hand to the wrong object. In contrast, the text-prompted segmenter keeps the distractor out of the observation of \method{}, which contains only the points of the named objects and the hand keypoints. As a result, the scene with a distractor looks to the policy much like the training scene.

% =====================================================================
% =====================================================================
% [2026-09-26] Table 1 (generalization) and Table 2 (ablation) side by side,
% both on Pick & Place only. Each minipage inputs one table body.
% =====================================================================
\begin{table}[t]
\small
\begin{minipage}[t]{0.46\linewidth}
\centering
% [2026-09-26] Pick & Place only; input inside the side-by-side float of tables/pnp_tables.tex
% (no table environment here). The three-task version is in git history (e6c54f1).
\caption{\textbf{Generalization.}
    Success rate (\%) on \taskpnp{} with $10$\% of the teleoperation data in the training scene (from \cref{tab:main-results}) and with an unseen distractor object. We denote \bestbox{best} values.
}\label{tab:generalization}
% [2026-09-26] both columns measured (Training = the 10% column of Table 1).
% [DIM-OFF 2026-09-26] dim-lighting scene removed by the user (dummy VITRA 23.4 / EgoVLA 6.3 / GR00T 7.8 / Ours 53.1); see git 0dde068.
\begin{NiceTabular}{lcc}
    \toprule
    Method & Training & w/ distractor \\
    \midrule
    VITRA        & 39.1 & 6.3 \\
    EgoVLA       & 14.1 & 0.0 \\
    GR00T~N1.7   & 15.6 & 0.0 \\
    \midrule
    \textbf{Ours} & \bestcell{56.3} & \bestcell{56.3} \\
    \bottomrule
\end{NiceTabular}

\end{minipage}\hfill
\begin{minipage}[t]{0.51\linewidth}
\centering
% [2026-09-26] Pick & Place only; input inside the side-by-side float of tables/pnp_tables.tex
% (no table environment here). The three-task version is in git history (e6c54f1).
\caption{\textbf{Ablation study.}
    Success rate (\%) on \taskpnp{} with $10$\% of the teleoperation data.
    \emph{w/o contact labels} pretrains without contact loss, \emph{binary labels} thresholds contact intensities \rev{at $0.2$}, and \emph{\rev{w/o displacement}} sets $\delta = 0$.
    \rev{$16$ trials per variant; $64$ for Ours (\cref{tab:main-results}).}
    We denote \bestbox{best} values.
}\label{tab:ablation}
% [2026-09-26] all values measured.
\setlength{\tabcolsep}{5pt}% [AI revision] keeps the longer "w/o displacement" label within the column
\begin{NiceTabular}{lcc}
    \toprule
    Component & Variant & Success rate \\
    \midrule
    Contact Pretrain & \rev{w/o contact labels} & 43.8 \\
    Contact Intensity & \rev{binary labels} & 37.5 \\
    Contact Offset & \rev{w/o displacement} & 25.0 \\
% [AR-OFF 2026-09-24] Deterministic AR ablation removed (the DiT is not a claimed contribution); search AR-OFF to restore.
%    Deterministic AR      & \tbd \\
    \midrule
    \textbf{Ours (Full)} & & \bestcell{56.3} \\
    \bottomrule
\end{NiceTabular}
% (end of the live table)

% =====================================================================
% [ICLR 2027] Previous per-object version (NeurIPS task set), kept for reference.
% =====================================================================
% \begin{table}
% \centering
% \small
% \caption{\textbf{Ablation study.}
%     Effect of removing individual components from \method{}. We report success rate (\%) on Pick and Place tasks.
%     \emph{w/o closing offset} keeps contact supervision but disables contact-force injection at deployment; \emph{w/o contact} removes the contact channel entirely; \emph{auto contact labels} replaces the manual contact annotation with labels predicted from video (\cref{app:auto-contact}).
%     \textbf{Bold} indicates the best result.
% }\label{tab:ablation}
% \begin{NiceTabular}{lcccccc}
%     \toprule
%     Method & Bottle & Box & Ball & Towel & Teddy & Avg. \\
%     \midrule
%     w/o AR       & 45.8 & 33.3 & 29.2 & 37.5 & 41.7 & 37.5 \\
%     w/o Pretrain & 91.7 & 54.2 & 58.3 & 70.8 & 62.5 & 67.5 \\
%     w/o closing offset  & 50.0 & 25.0 & 25.0 & \tbd & \tbd & \tbd \\
%     w/o contact         & 37.5 & 20.8 & 16.7 & \tbd & \tbd & \tbd \\
%     auto contact labels & 83.3 & 62.5 & 58.3 & \tbd & \tbd & \tbd \\
%     \midrule
%     \rowcolor{green!10}
%     \textbf{Ours (Full)} & \textbf{95.8} & \textbf{75.0} & \textbf{70.8} & \textbf{87.5} & \textbf{79.2} & \textbf{81.7} \\
%     \bottomrule
% \end{NiceTabular}
% \end{table}

\end{minipage}
\end{table}

\subsection{Ablation Study}
\label{subsec:exp_ablation}

We ablate the contact design of \method{} on \taskpnp{} with $10$\% of the teleoperation data (\cref{tab:ablation}). Every component contributes, \ie large-scale contact labels add $12.5$ points, graded intensities $18.8$ points, and \rev{the displacement} $31.3$ points.

% [AR-OFF 2026-09-24] Deterministic AR ablation removed (the DiT is not a claimed contribution); search AR-OFF to restore.
% \paragraph{Stochastic action generation.}
% First, we replace the DiT with a deterministic autoregressive transformer, which regresses each step's keypoints and contact from the previous step under an $\ell_1$ loss, while keeping the input encoders and pretraining unchanged. This ablation (\emph{deterministic AR}) achieves \tbd\% average success, compared to \tbd\% for the full model, with the largest drop on \todo{task}.

\paragraph{Contact labels.}
First, we pretrain without the contact loss (\emph{w/o contact labels}), so the contact head learns contact only from our $200$ human demonstrations instead of about $1$M episodes. The predicted keypoints are unaffected, since the contact head is detached, yet the success rate drops to $43.8$\%, as the predicted contact is often late or missing. This shows the benefit of labeling contact automatically at the scale of the pretraining corpus. Next, replacing the contact intensities with binary labels \rev{during fine-tuning} (\emph{binary labels}) lowers the success rate to $37.5$\%. Binary contact tells the robot when to press but not how firmly, so the displacement jumps between zero and the full $\delta$. As a result, the robot may close or open its hands prematurely, leading to suboptimal grasp poses or even squeezing small objects out of its grasp.

\paragraph{\rev{Contact-driven displacement.}}
Finally, \rev{the displacement} contributes the most, as the $\delta = 0$ deployment of \cref{subsec:exp_main} shows ($25.0\% \to 56.3\%$). With the displacement, the fingers press into the object and hold it firmly, whereas without it they stop at the surface, so the object often slips when the arm lifts it, especially the heavy bottle. Hence, beyond reaching the right points, a multi-fingered hand must press on the object, which contact enables.
% [CONTACT-DETACH 2026-09-24] The contact head is detached and contact is not an input, so removing contact prediction equals disabling the force injection; the separate w/o contact ablation is merged into w/o force injection.
% (was) ... and removing the contact head and its loss (\emph{w/o contact}) lowers it to \tbd\%. We note that, in the six-keypoint variant, these two ablations failed differently, \ie losing the object in transport versus stalling near it without committing to the grasp. This indicates that contact supervision shapes the policy during learning as well as producing force at deployment.

% We report the quality of the contact labels in \cref{app:auto-contact}, and analysis on retargeting with a widely used six-keypoint variant of \method{} in \cref{app:retargeting}.
% =====================================================================
% Conclusion + Limitations
% =====================================================================
\enlargethispage{2\baselineskip}% arXiv layout: keep the conclusion on one page
\section{Conclusion}
\label{sec:conclusion}
In this paper, we propose \method, a bimanual policy for multi-fingered robot hands that learns from human videos with few teleoperated demonstrations.
Our key idea is to treat contact as an action shared by human and robot hands, which we label automatically from ordinary videos and \rev{apply to the robot hand}.
% [ORIG 2026-09-26f] Conclusion sentence before aligning with the abstract:
% In our experiments on a real bimanual robot, \method{} outperforms Vision-Language-Action models pretrained on human videos when teleoperated demonstrations are scarce, and the contact-as-action representation is central to this result.
On a real bimanual robot, \method{} outperforms Vision-Language-Action models pretrained on human videos on all three tasks at every amount of teleoperated demonstrations, and both the contact intensity and \rev{the displacement it drives} contribute substantially to this gain.
% [ORIG 2026-09-26f] Conclusion sentence before aligning with the abstract:
% Overall, our work highlights the effectiveness of learning contact from human videos as an action shared with robot hands, and we believe our work could inspire researchers to further leverage it in the future.
Overall, our work highlights that human videos can teach robot hands not only where to move but also how firmly to press, and we hope it inspires further research on learning contact-rich skills from human videos.

\paragraph{Limitations.}
% [ORIG 2026-09-26e] Limitations before dropping the IK-residual item:
% Several limitations remain. First, the policy is only as good as its automatic labels, whose errors propagate into training. Second, since the contact intensity is estimated from videos rather than measured, the applied force is calibrated only indirectly, \ie through task success. Third, inverse kinematics cannot reach all 21 keypoint targets exactly, and the policy never observes the residual. Finally, \method{} relies on sensed depth and a fixed egocentric viewpoint, and our evaluation covers three tasks on one robot. Beyond these, soft objects such as the plastic bag push back only weakly, so contact on them is less well defined. Far from a dead end, we see this as a wide-open frontier, \ie learning from human videos how firmly to handle deformable objects.
% [ORIG 2026-09-26f] Limitations before trimming to fit page 9:
% Several limitations remain. First, the policy is only as good as its automatic labels, whose errors propagate into training. Second, since the contact intensity is estimated from videos rather than measured, the applied force is calibrated only indirectly, \ie through task success. Finally, \method{} relies on sensed depth and a fixed egocentric viewpoint, and our evaluation covers three tasks on one robot. Beyond these, soft objects such as the plastic bag push back only weakly, so contact on them is less well defined. Far from a dead end, we see this as a wide-open frontier, \ie learning from human videos how firmly to handle deformable objects.
First, the policy inherits the errors of its automatic labels. Second, since contact is estimated from videos rather than measured, the applied force is calibrated only indirectly, \ie through task success. Finally, \method{} relies on sensed depth and a fixed egocentric viewpoint, and our evaluation covers three tasks on one robot. Beyond these, soft objects such as the plastic bag push back only weakly, so contact on them is less well defined. Far from a dead end, we see this as a wide-open frontier, \ie learning from human videos how firmly to handle deformable objects.

\section*{Acknowledgments and Disclosure of Funding}
This research was supported by the ``Advanced GPU Utilization Support Program'' funded by the Government of the Republic of Korea (Ministry of Science and ICT).

\bibliographystyle{plainnat}
\bibliography{ref}

\clearpage
\appendix
\crefalias{section}{appendix}
\section{Hand Tracking with Contact}
\label{app:hand-tracker}

We use the \tracker{} hand tracker~\citep{rlhnd2026}, which jointly estimates, from monocular egocentric video, the MANO parameters of each hand and a contact probability at each vertex of its mesh. It turns a pre-trained Cosmos~3~\citep{nvidia2026cosmos3} video diffusion backbone into a deterministic clip-level feature extractor via clean-latent conditioning, so that the backbone's priors on hand motion and hand--object interaction carry over to tracking. Its pose stream predicts anatomically plausible joint angles, \ie it disables the twist and spread of the PIP and DIP joints, and can be conditioned on the hand shape, as described next. It processes a video in clips of $81$ frames, at about $7$\,ms of model forward time per frame for both hands on a single H100 GPU. On our demonstrations, we run it on the right view of the stereo camera with the rectified intrinsics, and it returns the 21 keypoints of each hand in the camera frame in the standard MANO layout, together with a per-frame presence flag.

\paragraph{Scale-consistent hand reconstruction.}
Crop-based per-frame trackers such as \texttt{HaWoR}~\citep{hawor2024} re-estimate the MANO~\citep{romero2022embodied} shape $\beta \in \mathbb{R}^{10}$ for every frame, so the predicted hand size drifts within a single video, \ie the length of the wrist-to-middle-fingertip bone chain varies with a standard deviation of $4.6$--$7.4$\,mm on three egocentric benchmarks.
They also re-estimate the metric distance of the hand independently at every frame, \eg \texttt{HaWoR} shows a depth jitter of $13.8$--$26.1$\,mm/frame$^2$, which directly affects the robot action space, whereas the clip-level decoding of the tracker reduces it to $1.5$--$1.6$\,mm/frame$^2$.
To also keep the hand size consistent, the tracker adds a cached shape $\beta_{\mathrm{cache}}$ to the hand tokens of its pose stream, which keeps the hand shape consistent within a video and even across videos of the same person:
\begin{equation}
\mathbf{X}_H = \mathbf{q}_H + g_\beta(\beta_{\mathrm{cache}}),
\label{eq:sc-hawor}
\end{equation}
where $\mathbf{q}_H$ is a learnable query and $g_\beta$ is a zero-initialized MLP.
In the training phase, the ground truth $\beta$ is used as $\beta_{\mathrm{cache}}$ with probability $0.5$.
At inference, $\beta_{\mathrm{cache}}$ is the shape predicted on the first clip in which the hand is visible in a sufficient fraction of frames, and it is reused for all clips of the video. The remaining scale--depth ambiguity is resolved at every frame against the stereo depth of the wrist (\cref{subsec:data}).

\paragraph{Tactile estimation.}
A separate tactile expert stream, trained with the pose stream frozen, predicts contact over the hand surface. It keeps one token per bone of the MANO skeleton and spreads it to the mesh vertices with the fixed linear blend skinning (LBS) weights of MANO, which avoids a costly attention over the vertices. Its output is a contact probability at each vertex, together with a force that we do not use. The contact output is trained with a positively re-weighted binary cross-entropy on per-vertex labels, \ie pressure above $1$\,kPa measured by a tactile glove~\citep{song2025opentouch} and a pressure pad~\citep{grady2022pressurevision}, and a signed distance of at most $5$\,mm to the object surface in hand--object datasets with object meshes.

\paragraph{Contact pooling.}
The tracker outputs a contact probability at each of the 778 vertices of the MANO mesh. We aggregate these probabilities at the 21 keypoints by a weighted sum with a fixed vertex-to-keypoint weight map, \ie the skinning weights of the MANO template with the fingertip regions separated from the distal joints, normalized to sum to one over the keypoint. The result lies in $[0,1]$ and grows with the area of the hand surface in contact around the keypoint, so we interpret it as how firmly the keypoint presses, \ie its contact intensity.

% \section{Contact-Label Quality}
% \label{app:auto-contact}

% \Method{} uses automatic contact labels exclusively (\cref{subsec:data}), so their quality bounds how much the policy can learn about contact. To measure it, we compare the contact intensities of the tracker with reference contact on held-out frames sampled from our in-house videos and from the pretraining corpus \todo{reference: tactile-glove recordings synchronized with the camera, or manual per-keypoint annotation}. Specifically, we pool the intensities to the 21 keypoints as in training, binarize them at \tbd{}, and report the precision, recall, and F1 per keypoint group, together with the fraction of contact onsets detected within $\pm$3 frames (\cref{tab:contact-quality}). \todo{results; which keypoint groups and scenes are hardest, \eg occluded fingertips or thin objects}

% \input{tables/contact_quality}

% \paragraph{Six-keypoint variant.}
% With the six-keypoint variant, which was trained on manual per-fingertip contact annotation, we measured how labels predicted from video by an early iteration of the tracker compared with the manual ones (\cref{tab:auto-contact}). As a result, the predicted labels agreed with the manual ones on 85.2\% of frames (\ie F1 of 0.731), with a median contact-onset offset of zero frames. Moreover, a policy fine-tuned on them reached 68.1\% on the three-object pick-and-place set, compared with \oursthree\% with manual labels. We note that this gap also measures the sensitivity of the policy to contact-label quality.

% \input{tables/auto_contact}

\section{Data Pipeline Details}
\label{app:data-details}

\paragraph{Human videos.}
The VITRA corpus~\citep{vitra2025} aggregates four egocentric human-video collections, \ie \texttt{Ego4D}~\citep{grauman2022ego4d}, \texttt{Ego-Exo4D}~\citep{grauman2024egoexo4d}, \texttt{Something-Something~v2}~\citep{goyal2017something}, and \texttt{EPIC-KITCHENS}~\citep{damen2018scaling}, with about $1$M episodes of video in total. It provides per-frame language captions, for which we use the pre-processed captions of its open-source repository, and MANO hand tracks reconstructed with \texttt{HaWoR}~\citep{hawor2024}. Our demonstrations are recorded per task with an ego-view ZED~Mini stereo camera and the operator's bare hands. Since no robot is involved, we collect our $200$ demonstrations in about $0.5$ person-hours, \ie $100$ for \taskpnp{} ($25$ per object) and $50$ for each bimanual task (\cref{app:setup}).

\paragraph{Object points.}
For our demonstrations, each task specifies the names of its objects, \eg ``gray ball'' and ``white container''. For the pretraining corpus, Qwen3-VL-8B-Instruct~\citep{bai2025qwen3vl} reads the first frame and the caption of each episode and returns the task-relevant objects, \eg \{bottle, bowl\} for ``pick the bottle and place it on the bowl''. In both cases, we use each name as a text prompt for SAM 3.1~\citep{meta2025sam3}, which segments the object in the first frame and tracks it through the video with its memory, and we lift $512$ points sampled uniformly at random from each mask to 3D, after discarding mask pixels on depth edges or outside $0.2$--$3$\,m. For our demonstrations, the depth comes from the stereo pair, computed by a Fast-FoundationStereo~\citep{wen2026fastfoundationstereo}. For the pretraining corpus, only single-view videos are available, so we estimate the relative depth of the scene with VGGT-Omega~\citep{wang2026vggtomega} and scale it so that it agrees with the wrist depth of the HaWoR hand tracks. Camera intrinsics come from each source dataset's metadata for the pretraining corpus and from the stereo calibration for our demonstrations. In both cases, we express the points of a sample in the camera frame at its observation time.

\paragraph{Hand keypoints.}
We use the standard 21-joint MANO layout~\citep{romero2022embodied}, \ie the 16 joints of the MANO joint regressor and the five fingertips taken from fixed mesh vertices (\cref{app:hand-tracker}). For the pretraining corpus, we read the 21 joints off the posed meshes of VITRA's HaWoR tracks, since coarse labels suffice to learn general hand--object motion. For our demonstrations, whose keypoints define the tasks, we use the hand tracker (\cref{app:hand-tracker}) and resolve the remaining scale-depth ambiguity between the hand and the stereo-measured object points at every frame. Specifically, we read the depth of the wrist surface from the stereo depth map, add $2$\,cm to approximate the wrist center, and scale each hand about the camera center so that its wrist lies at this depth, which preserves its projection in the image. Then, we smooth the per-frame scale with a temporal median filter and interpolate it over frames in which the wrist is occluded. The teleoperated demonstrations pass through the same object pipeline, and their hand keypoints come from forward kinematics of the measured joint states (\cref{app:wuji}).

\section{Architecture Details}
\label{app:arch-details}

\paragraph{Observation encoding.}
Each observation stream is encoded into $512$-dim tokens, and each group of tokens is preceded by a learned delimiter token, \ie one each for the language, the objects, the camera, and the hands. The language instruction is encoded by a Sentence Transformer~\citep{reimers2019sentencebert} and projected by an MLP into a single token. Each task-relevant object contributes a \emph{semantic} token, obtained by encoding its name with the same Sentence Transformer and an MLP, followed by a \emph{geometry} token, obtained by encoding its $512$ points with PointNet~\citep{qi2017pointnet}, \ie a shared per-point MLP followed by max-pooling. We cap the number of objects at four and fill unused slots with a zero embedding. The 21 keypoints of each hand are concatenated over the two hands into a $126$-dim vector and projected by an MLP into one hand token, where an absent hand is zero-padded. Finally, the camera extrinsics are projected by an MLP into one more token. Since every point of a sample is expressed in the camera frame at its observation time, the extrinsics are the identity throughout our data.

\paragraph{Diffusion transformer.}
The DiT consists of $12$ blocks with adaptive layer normalization, a width of $768$, and $12$ attention heads, and a linear layer maps the observation tokens to this width. The $H=16$ action tokens cover $0.8$\,s at $20$\,Hz. The sequence is processed with causal self-attention, so that every action token attends to all observation tokens and to the action tokens before it, and the flow time is the only input to the adaptive layer normalization. The target chunk is normalized per step and coordinate with statistics of the training set. At inference, we integrate the velocity from noise with $6$ Euler steps, add the resulting displacements to the current keypoints, and read the contact intensities from the last step. When a hand is absent, we set its noise to zero, exclude its keypoints and contact from both losses through per-hand masks, and ignore its predictions at deployment. We treat the unused hand of our unimanual task in the same way.

% [AR-OFF 2026-09-24] Deterministic AR ablation removed (the DiT is not a claimed contribution); search AR-OFF to restore.
% \paragraph{Deterministic autoregressive ablation.}
% The \emph{deterministic AR} ablation (\cref{subsec:exp_ablation}) replaces the DiT with an autoregressive transformer that regresses each step's keypoints and contact from the previous step under an $\ell_1$ loss, while keeping the encoders and pretraining unchanged.

\paragraph{Reference frame.}
The camera is mounted to approximate the egocentric viewpoint of the human demonstrations and stays fixed during our tasks, so the camera frame at deployment is also the world frame. We note that this is a convention rather than a constraint. Specifically, the policy consumes and emits 3D points, and the camera pose relative to the robot base follows from forward kinematics, so a different camera pose amounts to a known rigid transform into the training convention and requires no retraining. Nevertheless, we have not evaluated viewpoint changes experimentally.

\section{Training Details}
\label{app:training}

\paragraph{Pretraining.}
We pretrain on the VITRA corpus ($\sim$1M egocentric episodes) for $100$k optimizer steps on four NVIDIA H100 GPUs with a batch size of $256$ per GPU, using AdamW with a learning rate of $10^{-4}$ and a weight decay of $10^{-4}$. Training uses bf16 mixed precision, gradient clipping at $\lVert g \rVert \le 1$, and a linear warmup over the first $1$k steps followed by a constant learning rate. During pretraining only, we add Gaussian noise with a standard deviation of $1$\,cm to the object points. Each forward pass generates an action chunk of $H = 16$ steps (\cref{subsec:policy_learning}), and pretraining takes approximately 6h.

\paragraph{Fine-tuning.}
We fine-tune from the pretrained checkpoint for $60$k steps with a batch size of $128$ and without object-point noise, keeping the optimizer, learning rate, weight decay, gradient clipping, and mixed precision of pretraining. The contact weight in \cref{eq:loss_ft} is $\lambda = 1$. Fine-tuning a single policy for all three tasks takes approximately 2h on a single A100 GPU. We apply the flow-matching loss to the $42$ hand keypoints and the contact loss to their intensities, while the object-point tokens carry observations and receive no supervision. We zero-pad a hand absent from a clip, as well as the unused hand of the unimanual task, and mask it out of both losses. When teleoperated demonstrations are included, they are pooled with the human demonstrations of all three tasks, and each training sample is a frame drawn uniformly at random from an episode drawn uniformly at random from the pool, \ie without a fixed ratio between human and robot data.

\paragraph{Ablation variants.}
The \emph{w/o contact labels} variant of \cref{tab:ablation} sets $\lambda = 0$ during pretraining and keeps the fine-tuning unchanged, so its contact head learns only from the contact labels of our human demonstrations. The \emph{binary labels} variant thresholds the contact intensities \rev{of our human demonstrations} at $0.2$, close to the Otsu threshold of their distribution on our demonstrations ($0.18$), \rev{during fine-tuning only, starting from the same pretrained checkpoint as the full model,} and is trained with the same loss.

\section{Robot Hand Setup}
\label{app:wuji}

\paragraph{Keypoint sites and normals.}
The kinematic model of each hand carries 21 sites at the locations corresponding to the MANO keypoints. Since the Wuji hand follows the joint layout of the human hand, \ie four joints per finger including the thumb's CMC, we map the keypoints one-to-one onto its model without hand-crafted offsets or manually placed sites: the wrist, CMC, MCP, PIP, IP, and DIP keypoints are the anchors of the corresponding joints, the fingertips are the tip sites of the manufacturer's model, and the wrist is the origin of the wrist body. For \rev{the contact-driven displacement} (\cref{subsec:inference}), we estimate the normal at each site from the flexion direction of the motor that drives it, \ie the direction in which the site moves when that motor closes the finger, and we recompute it at every pose rather than fixing it at a reference pose.

\paragraph{Inverse kinematics.}
Since human and robot hands share the 21-keypoint layout, retargeting reduces to inverse kinematics on the displaced targets $\tilde{\mathbf{x}}_{1:21}$ of each hand (\cref{eq:contact-displacement}). First, we rebuild the predicted hand with the robot hand's own bone lengths while keeping the predicted bone directions, since the robot cannot shorten a link to match a smaller predicted hand and would otherwise curl its fingers instead. Then, we solve the IK in two stages per side, with the torso and the head fixed. The seven arm joints first track the wrist and the four finger MCP keypoints, \ie the palm, and the \wujidof{} joints of the hand then track all keypoints with the arm fixed. Each stage minimizes a weighted sum of squared keypoint errors with a small temporal regularization toward the previous solution, subject to the joint limits, using L-BFGS-B. The weight of each keypoint grows with its predicted contact, \ie $w_k \propto b_k (1 + \gamma\,\hat{c}_k)$ with a base weight $b_k$ and $\gamma = 2$. The contact-driven displacement enters only the hand stage, \ie we solve it once for the predicted targets, evaluate the normals at that pose, and solve it again for the displaced targets. With 21 targets per hand, the hand stage is over-determined on the \wujidof{}-DoF Wuji hand, so the robot hand cannot reach every target exactly, and the least-squares solution distributes the residual over the sites.
% , which we report in \cref{app:retargeting}.

\paragraph{Wuji hands on the RB-Y1.}
The Wuji Hand~2 is an anthropomorphic hand with \wujidof{} actuated joints, four per finger, and two of them are mounted on the seven-DoF arms of the RB-Y1. A ZED Mini stereo camera mounted on the robot's head provides the observation, and we express all points in its right rectified camera frame, whose pose follows from the calibrated extrinsics and the head and torso joints, which stay fixed during our tasks. The joint targets of each $20$\,Hz step are linearly interpolated to $100$\,Hz for the arms and $500$\,Hz for the hands, and each step is limited by the joint velocity limits of the robot's safety configuration. After executing a chunk, the robot holds its last command for two steps, \ie $100$\,ms, before the next observation, so that the arms settle on their targets. We fine-tune the policy on the RB-Y1's own teleoperated demonstrations (\cref{app:teleop}).

% [INSPIRE-OFF 2026-09-24] OpenArm + Inspire content, off until those experiments exist; search INSPIRE-OFF to restore.
% \paragraph{Inspire hands on the OpenArm.}
% The Inspire RH56F1 hand has six actuated DoF. Two hands are mounted on the OpenArm \todo{mounting, controller, and control rate}.

\section{Task Setup}
\label{app:setup}

% [ICLR 2027] The figures of the previous task set are kept below as comments
% (fig5-real-world-task-setup.pdf, fig6-pnp-object-list.pdf) until new ones exist.
% \begin{figure}[t]
%     \centering
%     \includegraphics[width=\linewidth]{fig5-real-world-task-setup.pdf}
%     \caption{\textbf{Real-world task setup.} ...}
%     \label{fig:task-setup}
% \end{figure}
% \begin{figure}[t]
%     \centering
%     \includegraphics[width=\linewidth]{fig6-pnp-object-list.pdf}
%     \caption{\textbf{Pick and Place object instances.} ...}
%     \label{fig:pnp-objects}
% \end{figure}

% =====================================================================
% [ICLR 2027] Task setup (2026-09-25): the authors'
% Figure7/8/9.pdf 
% Placed directly above the
% Appendix - task setup.
% =====================================================================
\begin{figure}[H]
\centering

\includegraphics[width=0.32\linewidth]{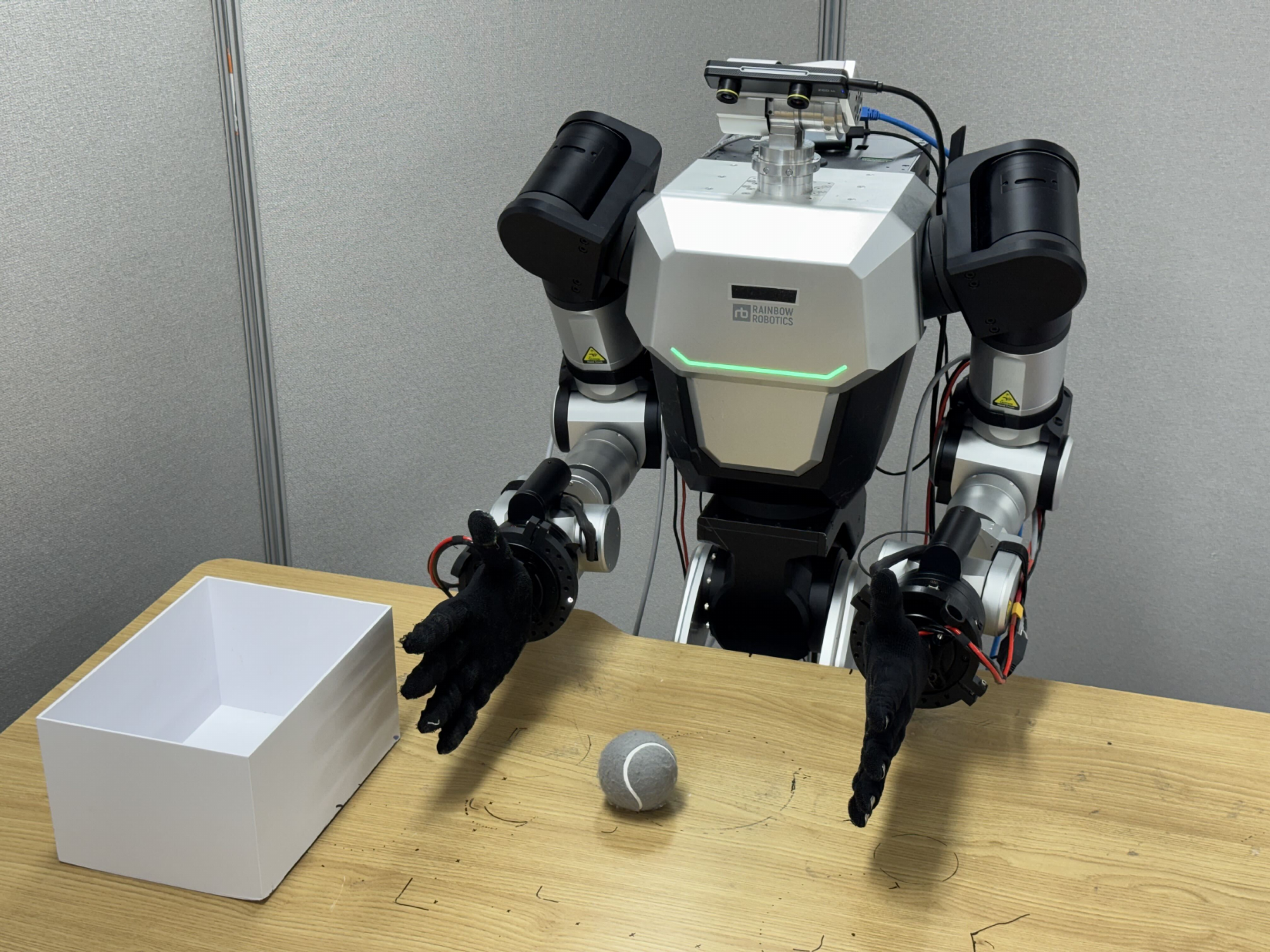}
\hfill
\includegraphics[width=0.32\linewidth]{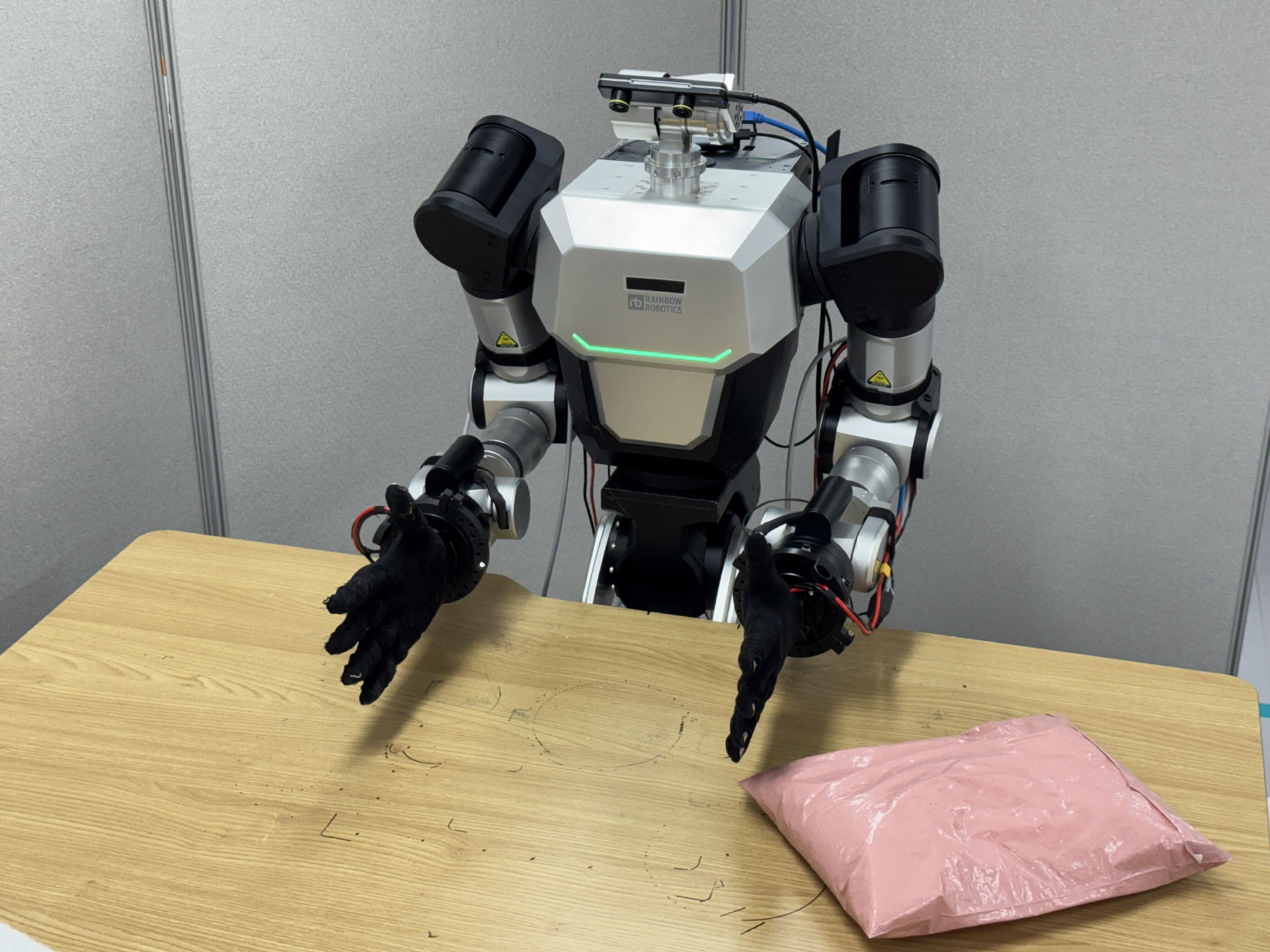}
\hfill
\includegraphics[width=0.32\linewidth]{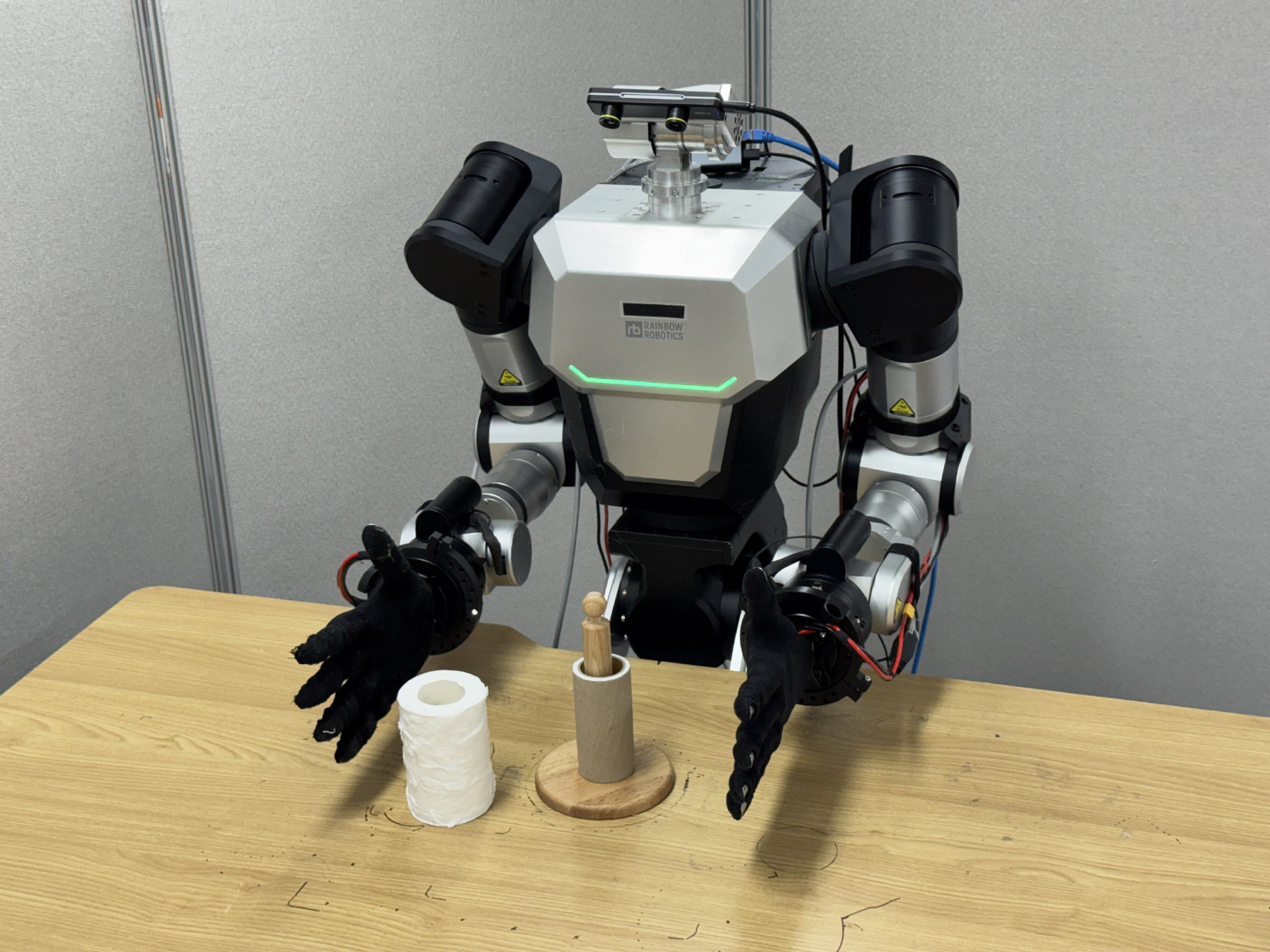}

\caption{\textbf{Task setups.}
Left: Pick \& Place (unimanual). 
Middle: Flip Plastic Bag (bimanual).
Right: Replace Tissue Roll (bimanual).
}
\label{fig:task-setups}
\end{figure}

\paragraph{\taskpnp{} (unimanual).}
The objects are a bottle, a box, a doll, and a ball, and the same policy handles all four. Each object is evaluated once at each position on a $4 \times 4$ grid. The target container is placed at a fixed position to the right of the robot. The robot uses its right hand to pick up the object and place it in the container.
Total of $100$ human demonstrations were collected, with $25$ demonstrations per object.

\paragraph{\taskbox{} (bimanual).}
We use a $25 \times 30$ cm plastic bag, randomly initialized on the left side of the robot.
The robot picks up the bag with its left hand and flips it over to reveal the label.
It then uses its right hand to push the flipped bag toward the target region on its right. Total of $50$ human demonstrations were collected for this task.

\paragraph{\taskroll{} (bimanual).}
The tissue roll is cylindrical, measuring $3 \times 4$ cm (diameter $\times$ height), while the empty core measures $2 \times 4$ cm.
The tissue holder is $7$ cm tall and is placed between the robot's hands, initially holding the empty core.
The robot removes the empty core with its left hand and places a new roll onto the holder with its right hand.
The new roll is randomly initialized within a circular region of $5$ cm diameter to the right of the holder. Total of $50$ human demos were collected for this task.

\section{Success Criteria}
\label{app:success}

We define task success as follows. Success judgments are made by a human evaluator observing the trial in real time. We run $16$ trials per task and object, \ie $64$ trials for \taskpnp{} with its four objects and $16$ trials for each bimanual task. On the bimanual tasks, a trial that completes only one of the two subtasks counts as a partial success and scores $0.5$.

\begin{itemize}[leftmargin=1.5em,itemsep=2pt]
  \item \textbf{\taskpnp{}.}  A trial is successful if the robot grasps the target object, lifts and transports it to the container, and releases it, placing the object inside the container.
  Timeout: $30$ seconds.
  \item \textbf{\taskbox{}.}  A trial is successful if the bag is flipped over and pushed into the target region.
  A trial is partially successful if the bag is flipped over but does not reach the target region.
  Timeout: $1$ minute.
  \item \textbf{\taskroll{}.} A trial is successful if the empty core is removed from the holder and the new roll is placed onto the holder.
  A trial is partially successful if the empty core is removed but the new roll is not successfully placed.
  Timeout: $1$ minute.
\end{itemize}

\section{Teleoperated Demonstrations}
\label{app:teleop}

Expert operators collect $200$ teleoperated demonstrations with a pair of MANUS gloves and two VIVE trackers in about $3$ person-hours, \ie a pool of $M = 100$ for \taskpnp{} ($25$ per object) and $M = 50$ for each bimanual task (\cref{tab:teleop-counts}). The $10$\% and $50$\% regimes keep a tenth and a half of each pool, \ie $10$ and $50$ demonstrations for \taskpnp{} and $5$ and $25$ for each bimanual task, and the $100$\% regime the whole pool, with the same subsets for every method. Teleoperated demonstrations enter each method in its native action space, \ie joint trajectories for VITRA, MANO parameters for EgoVLA, relative end-effector actions for GR00T~N1.7, and, for \method{}, the 21 keypoints of each hand from forward kinematics of the measured joint states, without contact labels, so that the contact loss is masked on them (\cref{subsec:policy_learning}).

\begin{table}[!htb]
\centering
\small
\caption{\textbf{Teleoperated demonstration pools.}
    Number of teleoperated demonstrations $M$ collected for each task on the RB-Y1 with Wuji hands; the 10\%, 50\%, and 100\% regimes of \cref{tab:main-results} use a tenth, a half, and all of the pool, respectively.}
\label{tab:teleop-counts}
\begin{tabular}{lccc}
    \toprule
    Robot & \taskpnp & \taskbox & \taskroll \\
    \midrule
    RB-Y1 + Wuji      & 100 & 50 & 50 \\
% [INSPIRE-OFF 2026-09-24] OpenArm + Inspire content, off until those experiments exist; search INSPIRE-OFF to restore.
%     OpenArm + Inspire & \tbd & \tbd & \tbd \\
    \bottomrule
\end{tabular}
\end{table}

\section{Baseline Details}
\label{app:baselines}

\paragraph{VITRA.}
We use the VITRA model~\citep{vitra2025}, which is pretrained on the same egocentric video corpus that \method{} uses for pretraining. Since VITRA's hand action space is defined in robot joint space, we construct the fine-tuning supervision from the human demonstrations as follows. For each demonstration, we run our hand-point extraction pipeline to obtain the 21-keypoint trajectory of each hand, and then convert it to a robot joint trajectory using the same IK solver used at \method{}'s deployment (\cref{subsec:inference}). Teleoperated demonstrations are used in their native joint space. At deployment, VITRA's predicted joint angles are sent directly to the controller, \ie bypassing the IK stage that \method{} uses to map keypoint targets to joint commands. We fine-tune it for $60$k steps with a global batch size of $64$.

% [BEING-OFF 2026-09-25] Being-H0 is no longer a baseline (introduced in Related Work only); search BEING-OFF to restore.
% \paragraph{Being-H0 and EgoVLA.}
% Being-H0~\citep{luo2025beingh0} and EgoVLA~\citep{yang2025egovla} pretrain Vision-Language-Action models on egocentric human video with hand pose as an intermediate action. We fine-tune each from its pretrained checkpoint on the same human demonstrations as \method{}. Being-H0 is supervised with joint trajectories obtained exactly as for VITRA.
\paragraph{EgoVLA.}
EgoVLA~\citep{yang2025egovla} pretrains a Vision-Language-Action model on egocentric human video with hand pose as an intermediate action. We fine-tune it from its pretrained checkpoint on the same human demonstrations as \method{}. At deployment, EgoVLA converts the predicted wrist pose to robot arm joints via inverse kinematics and maps the predicted hand pose to robot hand joints using its retargeting MLP. We train its retargeting MLP once using all 200 robot demonstrations and kept fixed upon all data regimes, to ensure consistent deployment on our evaluation setup. 

\paragraph{GR00T N1.7.}
GR00T~N1.7~\citep{nvidia2026gr00tn17} is pretrained on cross-embodiment robot data and on the 20K hours of egocentric human video of EgoScale~\citep{zheng2026egoscale} with a relative end-effector action space shared between human and robot. Following EgoScale~\citep{zheng2026egoscale}, we convert our human demonstrations into corresponding robot-compatible action representations. We fine-tune GR00T N1.7 from its public checkpoint for $60$k steps with a global batch size of $64$, using our converted human and teleoperated robot demonstrations.

\paragraph{Other methods.}
DexVIP~\citep{mandikal2022dexvip} and VideoDex~\citep{shaw2023videodex} also learn multi-fingered policies from human videos, but they have no public implementation, so we do not compare against them.

\clearpage% [AI revision] start the new appendix on a fresh page
% =====================================================================
% [AI revision 2026-11-14] Analyses added during the ICLR 2027 review (rebuttal).
% Everything in this file is new; it renders in blue while \showrevisiontrue.
% =====================================================================
\section{\texorpdfstring{\rev{Additional Analyses}}{Additional Analyses}}
\label{app:additional}
{\revcolor
We report additional analyses. Unless stated otherwise, the real-robot results follow the protocol of \cref{tab:main-results} with $10$\% of the teleoperation data, and each variant is evaluated on $16$ trials per task (on \taskpnp{}, $4$ objects $\times$ $4$ positions with one trial each, as in \cref{tab:ablation}). \method{} on \taskpnp{} is the $64$-trial result of \cref{tab:main-results}.

\paragraph{Accuracy of the contact labels.}
We evaluate the hand tracker (\cref{app:hand-tracker}) on the held-out test splits of OpenTouch~\citep{song2025opentouch} (egocentric video with a tactile glove; $23$k hand-frames) and PVDB~\citep{grady2022pressurevision} (pressure pad; $90$k hand-frames), whose training splits supervise its contact output. We measure both the per-vertex contact and the intensity pooled to the $21$ keypoints as in \cref{subsec:data}, against the ground truth pooled in the same way (\cref{tab:app-tracker}). The tracker ranks contact vertices almost perfectly, and the pooled intensity correlates well with the pooled ground truth. The \tracker{} paper also reports a vertex contact AUROC of $0.96$ on HOT3D and $0.94$ on ARCTIC, two egocentric datasets with contact derived from hand and object meshes~\citep{rlhnd2026}.

\paragraph{Contact intensity and force.}
The intensity is a graded measure of how firmly each keypoint presses, not a calibrated force (\cref{subsec:data,sec:conclusion}). We test its relation to force directly in two ways (\cref{tab:app-force}). First, on the same test splits, which also record hand force, we correlate the pooled intensity with the measured hand force. The intensity rises with pressing force, even among contact frames alone, so it carries more than whether contact occurs. Contact area alone correlates with force about as strongly ($\rho = 0.75$--$0.78$), so the intensity reflects a contact extent that co-varies with pressing strength. Second, as a supplementary check on the robot, which has no force or tactile sensing, we correlate the intensity that \method{} predicts on held-out teleoperation episodes with the joint effort reported by the driver of the Wuji hand, which rises when a joint is obstructed. The predicted intensity also rises with the joint effort on all three tasks.

\paragraph{Sensitivity to $\delta$.}
We chose $\delta$ in \cref{eq:contact-displacement} from a coarse sweep over $\{2.5, 5, 10\}$\,cm on the robot, with one value shared across all keypoints, objects, and tasks (\cref{tab:app-delta}). What matters is a non-zero displacement rather than its exact scale, \ie removing it ($\delta = 0$) lowers the success rate on every task, whereas the success rate changes much less across $\delta = 2.5$--$10$\,cm, a $4\times$ range, except on \taskbox{}, where all values are low (at most $15.6$\%). Since $\delta$ was chosen on these same trials, we note that \method{} would still exceed every baseline of \cref{tab:main-results} with $10$\% of the teleoperation data at $\delta = 2.5$ or $10$\,cm on \taskpnp{} and \taskroll{}, and at $\delta = 10$\,cm also on \taskbox{}. The scale is tied to that of the intensities, \ie the 99th percentile of the predicted intensity is $0.26$--$0.41$ on our tasks, so at $\delta = \contactoffset$ the displacement stays below about $2$\,cm in $99$\% of cases, within the $2.5$\,cm bound of \cref{subsec:inference}.

\paragraph{Simpler closure strategies.}
The \emph{binary labels} variant of \cref{tab:ablation} applies the full $\delta$ whenever contact is predicted, whereas the intensities that \method{} predicts rarely exceed $0.5$, so it closes the hand much harder. We therefore compare two closure rules at a matched intensity, replacing the intensity in \cref{eq:contact-displacement} with $s = 0.34$, the mean intensity of the human labels where the binary label marks contact (\cref{tab:app-closure}, left). \method{} predicts a similar $0.29$ on average where its intensity exceeds $0.2$, so $s$, if anything, presses slightly harder. The binary rule applies $s$ only where the binary-label policy predicts contact, and the fixed offset applies it to every keypoint at all times ($1.7$\,cm). Both keep the contact-weighted IK, so only the closure rule differs. Graded contact outperforms both, and the fixed offset performs worst, as it closes the fingers before they reach the object. We also separate the two uses of contact at deployment by replacing the contact-weighted IK with uniform weights, with and without the displacement (\cref{tab:app-closure}, right). The displacement accounts for most of the gain ($31.3$--$37.5$ points), and the contact-weighted IK adds a smaller benefit ($6.3$--$12.5$ points).

\paragraph{Contact ablations on the bimanual tasks.}
We repeat the ablations of \cref{tab:ablation} on \taskbox{} and \taskroll{} (\cref{tab:app-bimanual-ablation}). The bimanual tasks show a similar ordering to \taskpnp{} (\emph{w/o contact labels} and \emph{binary labels} tie on \taskbox{}), with the largest drop from removing the displacement.

\paragraph{Full and partial success over repeated evaluations.}
We evaluate every method of \cref{tab:main-results} four times on both bimanual tasks and report the full success, \ie both subtasks completed, and the success with partial credit, \ie the metric of \cref{tab:main-results} (\cref{tab:app-repeats}). All repeats use the same $16$ initial layouts, so the standard deviation measures the variability of real-robot execution, not variation across sets of initial layouts. \method{} achieves the highest mean success on both metrics in every bimanual setting.

\paragraph{Fine-tuning without teleoperated demonstrations.}
We fine-tune \method{}, GR00T N1.7, and VITRA on the $200$ human demonstrations alone and deploy them as in \cref{tab:main-results} (\cref{tab:app-human-only}). Trained on the human demonstrations as is, every method fails. The robot hand looks unlike any hand in the training images of the baselines, so they produce no meaningful actions. \method{} sees both hands as the same $21$ keypoints and approaches the correct object, but predicts a human-sized hand, whose span is $0.87$--$0.95$ of that of the robot hand. Even after deployment rescales the bone lengths (\cref{app:wuji}), the predicted wrist placement and finger directions fit a smaller hand, so the fingers do not close around the object. We then retarget the human hand labels to the robot hand by fitting its $21$ keypoints with its kinematic model at every frame, keeping the contact labels and still using no teleoperated demonstrations. This policy succeeds on all three tasks, reaching $44$--$71$\% of the success rates with $10$\% of the teleoperation data. Hence, much of what the few teleoperated demonstrations provide is the geometry of the robot hand, which a kinematic model can partly supply.
}

\begin{table}[!tbp]
\centering
\small
\revcolor
\caption{\textbf{Accuracy of the contact labels} on the held-out test splits.}
\label{tab:app-tracker}
\begin{tabular}{llcc}
    \toprule
    Contact & Metric & OpenTouch & PVDB \\
    \midrule
    Per vertex & AUROC & 0.98 & 0.98 \\
    Pooled to keypoints & Spearman $\rho$ & 0.73 & 0.65 \\
    \bottomrule
\end{tabular}
\end{table}

\begin{table}[!tbp]
\centering
\small
\revcolor
\caption{\textbf{Contact intensity and force.} Spearman $\rho$ with $95$\% intervals from a bootstrap over sequences or episodes. Top: pooled intensity of the human labels against measured hand force (per frame, mean intensity over the $21$ keypoints against total hand force; OpenTouch $23$k frames from $190$ sequences, PVDB $90$k frames from $1{,}668$ sequences). Bottom: intensity predicted by \method{} ($10$\% teleoperation data) against the joint effort of the Wuji hand on held-out teleoperation episodes (per frame, mean intensity over the $21$ keypoints against summed effort over the $20$ finger joints; $90$, $45$, and $45$ episodes).}
\label{tab:app-force}
\begin{tabular}{lcc}
    \toprule
    Human hand force & OpenTouch & PVDB \\
    \midrule
    All frames & 0.77 [0.72, 0.80] & 0.66 [0.64, 0.67] \\
    Contact frames only & 0.51 [0.40, 0.59] & 0.45 [0.40, 0.49] \\
    \bottomrule
\end{tabular}

\vspace{0.6em}
\begin{tabular}{lccc}
    \toprule
    Robot joint effort & \taskpnp & \taskbox & \taskroll \\
    \midrule
    \method{} & 0.73 [0.71, 0.75] & 0.51 [0.43, 0.57] & 0.68 [0.66, 0.70] \\
    \bottomrule
\end{tabular}
\end{table}

\begin{table}[!tbp]
\centering
\small
\revcolor
\caption{\textbf{Sensitivity to $\delta$.} Success rate (\%) of \method{} with $10$\% of the teleoperation data; $\delta = \contactoffset$ is the setting of \cref{tab:main-results}.}
\label{tab:app-delta}
\begin{tabular}{lccc}
    \toprule
    $\delta$ & \taskpnp & \taskbox & \taskroll \\
    \midrule
    $0$ & 25.0 & 0.0 & 9.4 \\
    $2.5$\,cm & 50.0 & 6.3 & 46.9 \\
    $5$\,cm & \textbf{56.3} & \textbf{15.6} & \textbf{53.1} \\
    $10$\,cm & \textbf{56.3} & \textbf{15.6} & 40.6 \\
    \bottomrule
\end{tabular}
\end{table}

\begin{table}[!tbp]
\centering
\small
\revcolor
\caption{\textbf{Closure strategies and uses of contact at deployment.} Success rate (\%) on \taskpnp{} with $10$\% of the teleoperation data. Left: closure rules, all with the contact-weighted IK. Right: displacement and IK weighting.}
\label{tab:app-closure}
\begin{tabular}{llc}
    \toprule
    Closure & Intensity in \cref{eq:contact-displacement} & Success \\
    \midrule
    \method{} & predicted, graded & \textbf{56.3} \\
    Binary (matched $s$) & $s$ where contact is predicted & 43.8 \\
    Fixed offset (matched $s$) & $s$ everywhere, always & 18.8 \\
    \bottomrule
\end{tabular}
\hfill
\begin{tabular}{lcc}
    \toprule
     & Contact-weighted IK & Uniform IK \\
    \midrule
    $\delta = \contactoffset$ & \textbf{56.3} & 50.0 \\
    $\delta = 0$ & 25.0 & 12.5 \\
    \bottomrule
\end{tabular}
\end{table}

\begin{table}[!tbp]
\centering
\small
\revcolor
\caption{\textbf{Contact ablations on all three tasks.} Success rate (\%) with $10$\% of the teleoperation data; one run of $16$ trials per task ($64$ for \method{} on \taskpnp{}). \method{} is the run of \cref{tab:main-results}. On the bimanual tasks, partial success counts $0.5$, as in \cref{tab:main-results}.}
\label{tab:app-bimanual-ablation}
\begin{tabular}{lccc}
    \toprule
    Variant & \taskpnp & \taskbox & \taskroll \\
    \midrule
    \method{} & \textbf{56.3} & \textbf{15.6} & \textbf{53.1} \\
    w/o contact labels & 43.8 & 12.5 & 43.8 \\
    Binary labels & 37.5 & 12.5 & 34.4 \\
    w/o displacement ($\delta = 0$) & 25.0 & 0.0 & 9.4 \\
    \bottomrule
\end{tabular}
\end{table}

\begin{table}[!tbp]
\centering
\small
\setlength{\tabcolsep}{3pt}
\revcolor
\caption{\textbf{Full and partial success over four repeats.} Mean $\pm$ standard deviation (\%) over four repeats of $16$ trials with the same initial layouts; the first repeat is the run of \cref{tab:main-results}. Top: full success, \ie both subtasks completed. Bottom: success with partial credit, \ie completing only the first subtask counts $0.5$, as in \cref{tab:main-results}.}
\label{tab:app-repeats}
\begin{tabular}{lcccccc}
    \toprule
     & \multicolumn{3}{c}{\taskbox} & \multicolumn{3}{c}{\taskroll} \\
    \cmidrule(lr){2-4}\cmidrule(lr){5-7}
    Full success & 10\% & 50\% & 100\% & 10\% & 50\% & 100\% \\
    \midrule
    VITRA      & 0.0 $\pm$ 0.0 & 17.2 $\pm$ 3.1 & 48.4 $\pm$ 3.1 & 0.0 $\pm$ 0.0 & 32.8 $\pm$ 6.0 & 50.0 $\pm$ 5.1 \\
    EgoVLA     & 9.4 $\pm$ 3.6 & 7.8 $\pm$ 3.1 & 35.9 $\pm$ 3.1 & 0.0 $\pm$ 0.0 & 0.0 $\pm$ 0.0 & 34.4 $\pm$ 6.3 \\
    GR00T N1.7 & 0.0 $\pm$ 0.0 & 12.5 $\pm$ 0.0 & 29.7 $\pm$ 3.1 & 0.0 $\pm$ 0.0 & 6.3 $\pm$ 5.1 & 20.3 $\pm$ 3.1 \\
    \method{}  & \textbf{10.9} $\pm$ 3.1 & \textbf{26.6} $\pm$ 3.1 & \textbf{56.3} $\pm$ 5.1 & \textbf{17.2} $\pm$ 3.1 & \textbf{45.3} $\pm$ 6.0 & \textbf{59.4} $\pm$ 6.3 \\
    \midrule
    Partial credit & 10\% & 50\% & 100\% & 10\% & 50\% & 100\% \\
    \midrule
    VITRA      & 7.0 $\pm$ 1.6 & 20.3 $\pm$ 3.1 & 48.4 $\pm$ 3.1 & 6.3 $\pm$ 2.6 & 51.6 $\pm$ 6.0 & 57.0 $\pm$ 6.9 \\
    EgoVLA     & 10.9 $\pm$ 3.1 & 17.2 $\pm$ 1.8 & 42.2 $\pm$ 3.1 & 12.5 $\pm$ 2.6 & 15.6 $\pm$ 2.6 & 48.4 $\pm$ 3.1 \\
    GR00T N1.7 & 8.6 $\pm$ 1.6 & 17.2 $\pm$ 1.8 & 30.5 $\pm$ 3.9 & 12.5 $\pm$ 0.0 & 25.0 $\pm$ 5.1 & 35.2 $\pm$ 1.6 \\
    \method{}  & \textbf{14.8} $\pm$ 1.6 & \textbf{30.5} $\pm$ 4.7 & \textbf{59.4} $\pm$ 5.1 & \textbf{50.8} $\pm$ 3.0 & \textbf{61.7} $\pm$ 1.6 & \textbf{74.2} $\pm$ 1.6 \\
    \bottomrule
\end{tabular}
\end{table}

\begin{table}[!tbp]
\centering
\small
\revcolor
\caption{\textbf{Fine-tuning without teleoperated demonstrations.} Success rate (\%); $16$ trials per task (the last row is \cref{tab:main-results}, with $64$ on \taskpnp{}). The baselines use the human demonstrations converted to their action spaces (\cref{app:baselines}). EgoVLA has no human-only variant, as its hand retargeting is trained on teleoperated demonstrations.}
\label{tab:app-human-only}
\begin{tabular}{llccc}
    \toprule
    Method & Data & \taskpnp & \taskbox & \taskroll \\
    \midrule
    GR00T N1.7 & human & 0.0 & 0.0 & 0.0 \\
    VITRA & human & 0.0 & 0.0 & 0.0 \\
    \method{} & human & 0.0 & 0.0 & 0.0 \\
    \method{} & human, retargeted hand & 25.0 & 9.4 & 37.5 \\
    \midrule
    \method{} & human + $10$\% teleop & 56.3 & 15.6 & 53.1 \\
    \bottomrule
\end{tabular}
\end{table}
\clearpage
% [AI revision] analyses added during the review

\section{Potential Societal Impact}
\label{app:societal-impact}

\Method{} lowers the number of teleoperated demonstrations needed to deploy multi-fingered hands, which can make dexterous robots more accessible, \eg for household assistance and manufacturing. However, it also raises two risks. First, \rev{how firmly \method{} presses} is set by contact intensities estimated from videos rather than measured, so a policy can press harder than intended on fragile objects or on people nearby. Hence, we recommend deploying it with joint torque or current limits and under human supervision, especially in assistive settings. Second, human videos can capture bystanders and private spaces. Our pretraining corpus is built from publicly released egocentric datasets (\cref{subsec:data}), and we record the in-house demonstrations with the consent of the operators.

\end{document}